\documentclass{article} 
\usepackage{iclr2027_conference,times}

\usepackage{amsmath,amsfonts,bm}

\def\eqref#1{equation~\ref{#1}}

\def\1{\bm{1}}

\DeclareMathAlphabet{\mathsfit}{\encodingdefault}{\sfdefault}{m}{sl}
\SetMathAlphabet{\mathsfit}{bold}{\encodingdefault}{\sfdefault}{bx}{n}

\usepackage{hyperref}
\usepackage{url}
\usepackage{hyperref}
\usepackage{url}
\usepackage{booktabs}
\usepackage{graphicx}
\usepackage[table]{xcolor}
\usepackage{booktabs,array}
\usepackage{tabularx}
\usepackage{longtable}
\usepackage{array}
\usepackage{needspace}
\usepackage{amsmath}
\usepackage{graphicx} 
\usepackage{wrapfig}
\usepackage{xcolor} 
\usepackage{float}

\title{LongContextVLA: Scaling Robot Memory to Hundreds of Images via Reasoning}

\author{Ji Woong Kim$^{*}$, Ke Wang\thanks{co-first authorship}, Ajay Sridhar, Aneesh Muppidi, Marcel Torne, Chelsea Finn \\
Stanford University\\
\texttt{jwbkim@stanford.edu} \\
}

\iclrfinalcopy 
\begin{document}
\raggedbottom
\maketitle
\vspace{-1.5em}
{\centering
  \href{https://jwbkim.github.io/longcontextvla/}{%
    \textcolor[HTML]{8C1515}{\nolinkurl{https://jwbkim.github.io/longcontextvla/}}}%
  \par}
  
\begin{figure}[H]
  \centering
  \setlength{\abovecaptionskip}{0pt}
  \includegraphics[width=\linewidth]{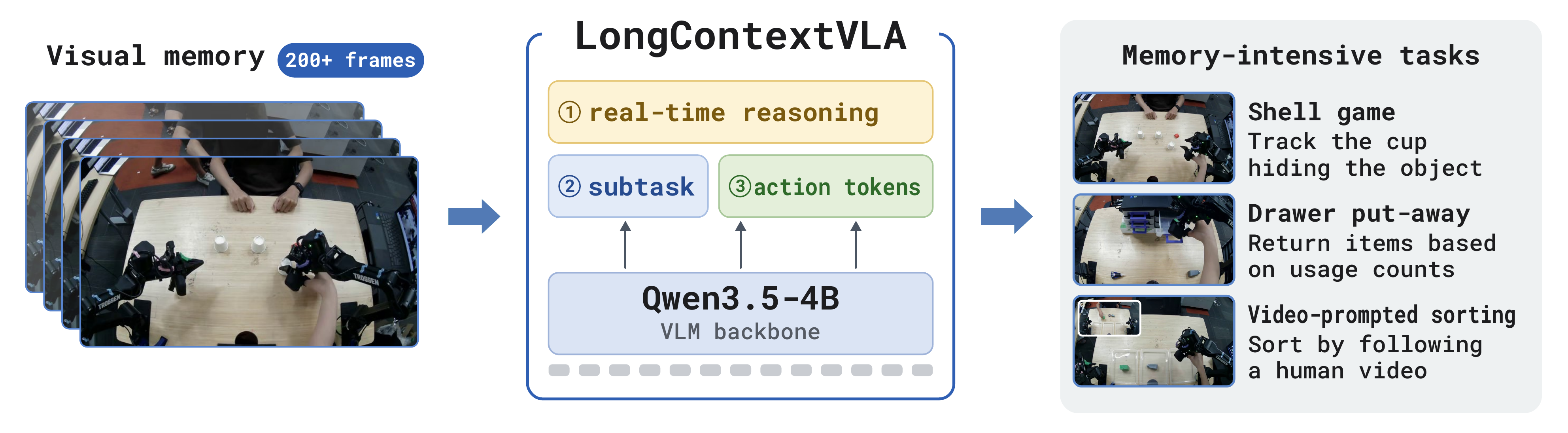}
  \vspace{-12pt}
\caption{\textbf{LongContextVLA overview.} LongContextVLA is a vision-language-action model that reasons over hundreds of images in real time. The model supports up to one million visual tokens (13.9k images) with 0.82\,s inference latency on a single H100 GPU, enabled by cached inference and parallel decoding of reasoning and actions. We evaluate the model on three memory-intensive  tasks: tracking a hidden object in a shell game, returning objects to drawers based on their usage history, and sorting objects by following a human video demonstration.}
\label{fig:teaser}
\end{figure}

\begin{abstract}
Many robot tasks require long-horizon memory, yet most vision-language-action (VLA) models condition only on current observations or a small set of past frames. We present LongContextVLA, a VLA model that reasons over hundreds of past images while maintaining real-time inference speed. Built on Qwen3.5-4B, LongContextVLA combines dense visual history with reasoning supervision that explicitly teaches the policy to interpret past events before generating actions. To reduce inference latency, we reuse cached visual features and model states, decode reasoning in parallel, and predict action tokens in groups. In real-robot shell-game and drawer put-away tasks, LongContextVLA generalizes to unseen shuffle sequences and drawer configurations, achieving an average success rate of 74.4\%, compared with 44.4\% for the strongest competing baseline. Ablation experiments show a 23.3-percentage-point improvement over training with subtask supervision alone. Separate latency evaluations measure inference times of 381 ms at 258k visual tokens (3.6k images) and 824 ms at one million tokens (13.9k images) on a single H100 GPU. Finally, we show that the memory context can support visual prompting, allowing the robot to infer sorting rules directly from human demonstration videos. Together, our results show that VLAs can reason over long, dense visual histories while maintaining real-time inference speed. 
\end{abstract}

\section{Introduction}


To realize the vision of general-purpose embodied intelligence, robots must seamlessly incorporate dense memory of the past when making decisions and manipulating objects in their surroundings. Consider a robot tasked with putting away tools and materials that were retrieved for a project an hour prior, or a robot that needs to disinfect all of the surfaces in an environment. Dense, long-term memory of past video observations would enable robots to complete tasks like these. However, training a generalist long-context policy presents multiple major challenges that have lead many prior robotic foundation models to avoid memory altogether~\citep{kim2024openvla,black_pi05,bjorck2025gr00t}. Processing many past frames introduces significant computation burden, while robot policies must operate in real-time to generate fast, smooth motions. Moreover, such memory introduces an influx of information that significantly complicates the learning problem. In this work, we study how to overcome these challenges to scale the context of generalist robot policies to hundreds of images.


Recent works have aimed to develop long-term memory in generalist policies by integrating a small number of frames as context or learning to use compressed, e.g. text-based, representations of the past, or both. Research on the former has used a handful of strided frames~\citep{DBLP:conf/rss/GhoshWPBMDHK0LT24,torne2026mem} or carefully selected keyframes~\citep{sridhar2026memer,mark2026bpp}. These methods sidestep the computational and learning challenges by using fewer frames of context, but either offer only dense, short-term memory from a few seconds or sparse, long-term memory that can miss important context. Compressed representations of the past, e.g. through textual summaries, offer an avenue for storing task-relevant information over long time-horizons~\citep{torne2026mem,dai2026robomme,shi2026memoryvla,jang2025contextvla}, but also can miss important context that might become relevant later and are not directly applicable to tasks that require detailed spatial or visual long-term memory. By studying dense, long-context visual memory, we aim to address these shortcomings and develop an approach that is applicable to tasks with a wide variety of memory demands.



To this end, we introduce LongContextVLA (LC-VLA), a vision-language-action (VLA) model that can ingest hundreds of visual frames for real-time decision making in memory-intensive tasks. Our model is based on Qwen3.5~\citep{qwen3.5}, a vision-language model (VLM) that natively supports context lengths of 262K tokens (extendable up to 1M tokens) and is pre-trained on Internet-scale data that includes video question answering problems over long sequences of frames. To unlock real-time use, we introduce two key design choices. First, since interaction at test-time provides streaming video, we cache computation from past images and only run encoding over newly received observations, substantially reducing inference costs at each timestep by amortizing across time. Second, we use tokenized action chunks with parallel decoding of multiple blocks of these tokens to further reduce inference costs under the real-time threshold. Beyond inference speed, we must be able to extract relevant information from video, and imitation learning to predict future actions is a relatively weak learning signal for end-to-end learning from dense video. We therefore train the VLA to reason over its own visual past with past timestamps before predicting what to do next in text and predicting actions. This objective teaches the VLA to explicitly understand its past before deciding what to do next. This reasoning is decoded in parallel to maintain fast inference.


We evaluate LongContextVLA in real-robot experiments on memory-intensive tasks, including a shell game and a drawer put-away task that requires remembering object-to-drawer associations and returning items based on their usage counts. Across unseen shuffle sequences and drawer configurations, LongContextVLA achieves an average success rate of 74.4\%, compared with 44.4\% for the strongest competing baseline. Ablations show that our model outperforms its subtask-only variant by 23.3 percentage points, highlighting the importance of reasoning supervision. Our inference implementation supports these capabilities at low latency, taking 381 ms at 258k visual tokens (3.6k images) and 824 ms at one million tokens (13.9k images) on a single H100 GPU. We also evaluate LongContextVLA in simulation via the RoboMME benchmark, where it achieves competitive performance against existing methods. Finally, we show that the memory context can support visual prompting, allowing the robot to infer sorting rules directly from human videos and generalize to unseen objects and object counts. Together, these results demonstrate that using long visual context is feasible for robotics, with reasoning making the history interpretable and useful, and efficient inference enabling real-time operation.

\section{Related Work}
\label{sec:related}

\noindent\textbf{Compact and Structured Memory.}
A common approach to robot memory is to summarize past observations into representations that are efficient to retain and process. ContextVLA~\citep{jang2025contextvla} compresses past observations into a context token, while ReMem-VLA~\citep{li2026remem} propagates information through frame-level and chunk-level recurrent queries. RoboTTT~\citep{jiang2026robottt} instead stores historical context in fast weights updated during inference. Other approaches preserve more explicit semantic structure. MEM~\citep{torne2026mem} combines compressed short-term video with long-term textual memory, while ConceptGraphs~\citep{gu2024conceptgraphs} constructs open-vocabulary 3D scene graphs for perception and planning. These representations support different spatial and temporal memory demands, but determine which aspects of past observations remain available for future decisions. Our work explores retaining dense visual history, motivated by tasks that require detailed motion tracking or recalling visual evidence whose relevance becomes clear only later.

\noindent\textbf{Frame Selection and Memory Retrieval.}
A complementary approach is to select relevant observations or retrieve stored information at decision time. MemER~\citep{sridhar2026memer} and Big Picture Policies~\citep{mark2026bpp} use task-relevant keyframes to provide historical context while limiting the number of observations processed by the policy. UniMem~\citep{osterberg2026unimem} combines visual keyframes with textual event memory, updating both when its event classifier identifies relevant transitions. Rather than selecting images directly, MemoryVLA~\citep{shi2026memoryvla} retrieves perceptual and cognitive features from a memory bank and consolidates redundant entries. HALO~\citep{shah2026memory} uses sparse attention over stored observations and actions, supported by video question-answering supervision. These approaches highlight the importance of identifying relevant evidence within a long history. LongContextVLA retains a temporally dense sequence of visual observations and trains the model to interpret it through timestamped reasoning, supporting tasks that require jointly tracking many successive events.

\noindent\textbf{Memory Supervision and Dense Visual History.}
Access to history alone does not ensure that a policy learns to use it effectively. Prior work introduces additional learning signals through past-action prediction~\citep{torne2025ptp}, time-contrastive initialization of memory representations~\citep{koo2026hamlet}, and reconstruction of salient visual patches~\citep{dashora2026workspacemodelslightweightrobotic}. These objectives encourage policies to preserve and use information beyond what is directly supervised by future actions. Closest to our work, concurrent approaches exploit the native video capabilities of pretrained VLMs. PonderPounce~\citep{choi2026ponderpounce} retains episode history in a VLM and asynchronously passes continuous representations to a separate action model, with supervision that includes subgoals and demonstration reasoning. SimpleMemVLA~\citep{yin2026simplememvla} processes video history and conditions an action expert on generated subtask representations. LongContextVLA investigates how explicit reasoning over past events improves generalization beyond subtask supervision alone. We pair this reasoning objective with parallel reasoning decoding, streaming history caching, and grouped action-token prediction, enabling the policy to use hundreds of past images while maintaining real-time inference.

\section{LongContextVLA}
\label{sec:method}

\subsection{Problem Setup}
\label{sec:setup}

We consider a policy $\pi_\theta$ that controls a robot from a long history of visual
observations. At each decision step $t$, the policy receives a language instruction
$\ell$, the robot's proprioceptive state $q_t$, the current left and right wrist images
$I_t^{\mathrm{left}}$ and $I_t^{\mathrm{right}}$, and a history of top-down images
$V_t = (I^{\mathrm{top}}_{0}, I^{\mathrm{top}}_{s}, I^{\mathrm{top}}_{2s}, \ldots,
I^{\mathrm{top}}_{t})$ sampled every $s$ steps from the start of the episode through the
current step. The full input, in the order consumed by the model, is
\begin{equation}
x_t = \bigl(V_t,\; I_t^{\mathrm{left}},\; I_t^{\mathrm{right}},\; \ell,\; q_t\bigr).
\end{equation}

Each demonstration step is annotated with three training targets, ordered as reasoning, subtask, and action chunk. The reasoning target $r_t$ describes the task-relevant events in the visual history and how they inform the robot's next step. We generate these reasoning labels using a separate LLM, OpenAI's Astra model. The subtask $u_t$ is a short description of what the robot should do next, such as ``pick up the block.'' Finally, the action chunk $A_t$ is a sequence of discrete tokens produced by a tokenizer that encodes the demonstrated actions over the next $H$ steps. The subtask and action chunk are sufficient for the robot to act; the reasoning provides additional supervision for interpreting the visual history.

\begin{figure*}[!t]
  \centering
  \setlength{\abovecaptionskip}{0pt}
  \includegraphics[width=\linewidth]
  {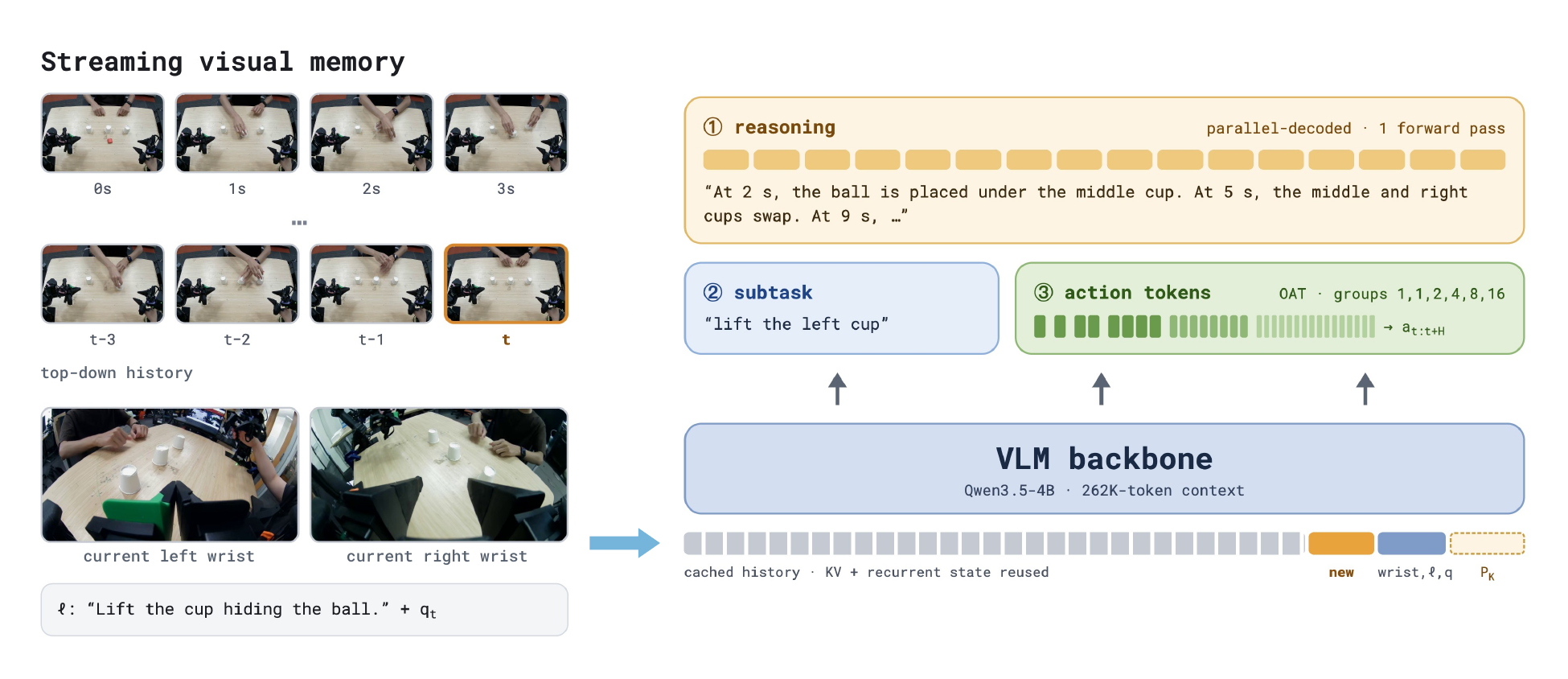}
  \vspace{-12pt}
\caption{\textbf{Architecture of LongContextVLA.} The model receives a history of top-down images from the start of the episode, together with the current wrist images, task instruction, and robot state. Only top-down images are retained in the visual history; past wrist images are not included. Cached visual features and model states are reused across decisions, so only newly received observations are encoded. The model generates timestamped reasoning over its visual history by decoding all reasoning tokens in parallel in a single forward pass. The policy then predicts the current subtask and generates action tokens in groups, conditioned on the reasoning representations.}
  \label{fig:model}
\end{figure*}

\subsection{Reasoning Across Memory}
\label{method_reasoning}

We use three training objectives that differ in how they supervise reasoning over the visual history. These objectives are combined into different training mixtures to obtain the model variants evaluated in our experiments. We first describe each objective, then specify the training mixture and inference procedure for each variant.

Throughout this section, we use $\mathcal{L}(y \mid c)$ to denote the standard autoregressive cross-entropy loss for a target token sequence $y = (y^1, \ldots, y^N)$ given a context $c$:
\begin{equation}
\mathcal{L}(y \mid c) =
-\sum_{i=1}^{N} \log \pi_\theta\bigl(y^i \mid c,\, y^{<i}\bigr).
\end{equation}

\paragraph{Training objectives.}

\begin{enumerate}
  \item \textbf{Subtask supervision.}
  The policy predicts the current subtask $u_t$, followed by the action chunk $A_t$, both autoregressively:
  \begin{equation}
  \mathcal{L}_{\mathrm{sub}} =
  \underbrace{\mathcal{L}(u_t \mid x_t)}_{\text{subtask}} +
  \underbrace{\mathcal{L}(A_t \mid x_t,\, u_t)}_{\text{action}}.
  \end{equation}

  \item \textbf{Autoregressive memory reasoning.}
  The policy is supervised to generate reasoning $r_t$ over its visual history, followed by the subtask and action chunk. Each output is predicted autoregressively with the preceding outputs in context:
  \begin{equation}
  \mathcal{L}_{\mathrm{narr}} =
  \underbrace{\mathcal{L}(r_t \mid x_t)}_{\text{reasoning}} +
  \underbrace{\mathcal{L}(u_t \mid x_t,\, r_t)}_{\text{subtask}} +
  \underbrace{\mathcal{L}(A_t \mid x_t,\, r_t,\, u_t)}_{\text{action}}.
  \end{equation}
  We use this objective during training only; none of our model variants generates reasoning autoregressively at inference.

  \item \textbf{Parallel memory reasoning.}
  To avoid decoding a long reasoning sequence token by token, we append a block $P_K$ of $K$ reserved tokens to the input. The reasoning tokens are predicted from these positions in parallel in a single forward pass, while the subtask and action chunk are predicted autoregressively:
  \begin{equation}
  \mathcal{L}_{\mathrm{par}} =
  \underbrace{-\sum_{k=1}^{K}
  \log \pi_\theta\bigl(r_t^k \mid x_t,\, P_K\bigr)}_{\text{parallel reasoning}} +
  \underbrace{\mathcal{L}(u_t \mid x_t,\, P_K)}_{\text{subtask}} +
  \underbrace{\mathcal{L}(A_t \mid x_t,\, P_K,\, u_t)}_{\text{action}}.
  \end{equation}
  Here, $r_t^k$ is the $k$-th reasoning token, with the target sequence padded to length $K$. Unlike the autoregressive reasoning objective, this objective predicts each reasoning token without conditioning on preceding reasoning tokens, since all $K$ tokens are decoded at once.
\end{enumerate}

\paragraph{Model variants and training mixtures.}
We train three variants of the same policy using different mixtures of these objectives:
\begin{itemize}
  \item \textbf{Subtask:} uses $\mathcal{L}_{\mathrm{sub}}$ alone.
  \item \textbf{Subtask + reasoning:} samples either
  $\mathcal{L}_{\mathrm{sub}}$ or $\mathcal{L}_{\mathrm{narr}}$,
  each with probability $1/2$.
  \item \textbf{Full model (ours):} samples
  $\mathcal{L}_{\mathrm{sub}}$, $\mathcal{L}_{\mathrm{narr}}$, or
  $\mathcal{L}_{\mathrm{par}}$, each with probability $1/3$.
\end{itemize}
The full model therefore has the expected training objective
\begin{equation}
\mathcal{L}_{\mathrm{full}} =
\tfrac{1}{3}\bigl(
\mathcal{L}_{\mathrm{sub}} +
\mathcal{L}_{\mathrm{narr}} +
\mathcal{L}_{\mathrm{par}}
\bigr).
\end{equation}

\paragraph{Inference.}
Both the subtask and subtask + reasoning variants generate only the subtask and action chunk at inference,
$x_t \mapsto (u_t, A_t)$. For the latter, autoregressive reasoning provides additional training supervision but is not generated at inference. The full model instead uses the reserved positions $P_K$ to decode reasoning in parallel, followed by autoregressive generation of the subtask and action chunk.

Unless otherwise stated, results reported as ours for the shell game, drawer task, RoboMME, and latency evaluations use the full model. The visual prompting task is an exception: it uses a policy trained with $\mathcal{L}_{\mathrm{sub}}$ alone and generates no reasoning. This experiment evaluates whether the memory context can serve as a visual prompt.


\begin{figure*}[!t]
  \centering
  \setlength{\abovecaptionskip}{0pt}
  \includegraphics[width=\linewidth]{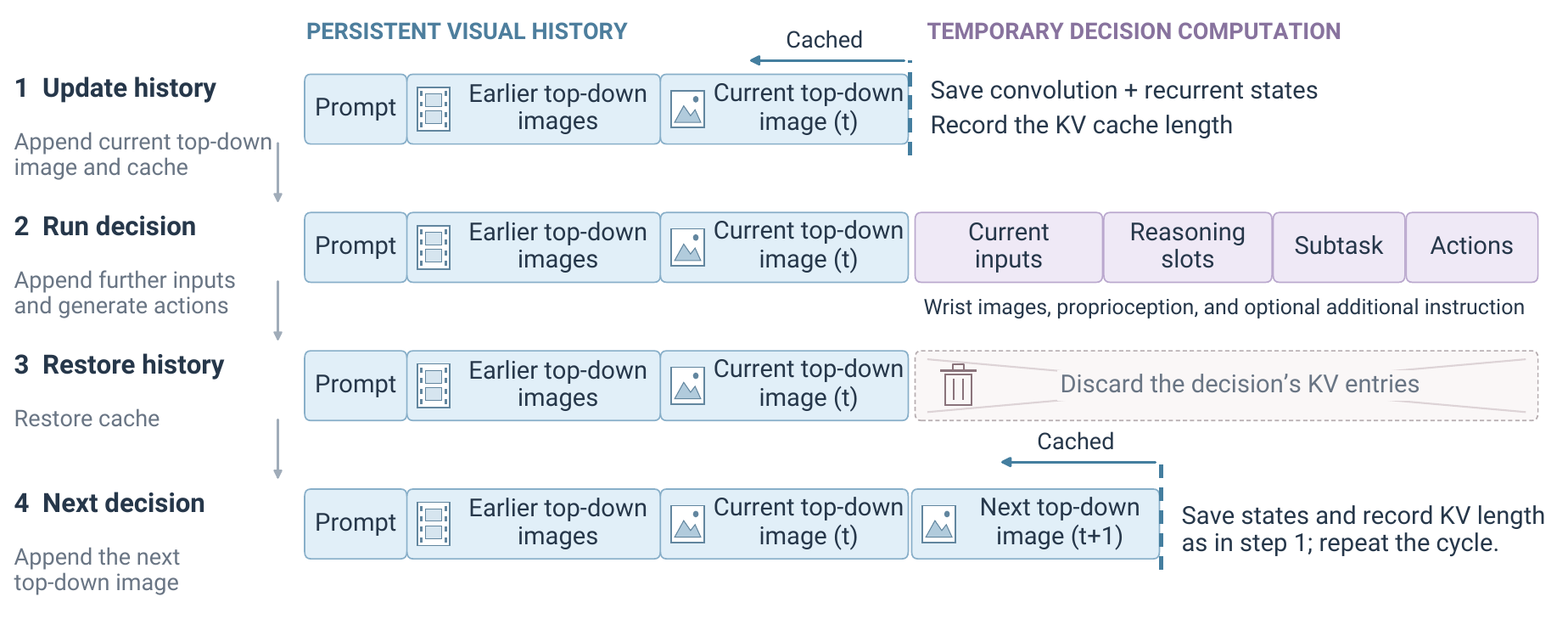}
  \vspace{-12pt}
\caption{{\textbf{Reusing the visual history across decisions.}
(1) We append the current top-down image to the cached history, save the convolution and recurrent states, and record the key--value (KV) cache length.
(2) We append the remaining inputs (current wrist images, proprioception, and any additional instruction) along with the reasoning slots, then generate the subtask and actions. These additions are temporary and are not retained in the history.
(3) We restore the saved states and discard the KV entries added during step 2, retaining only the prompt and top-down visual history.
(4) We append the next top-down image and repeat the cycle.
Blue blocks indicate persistent context; purple blocks indicate temporary decision-specific computation.}}
  \label{fig:history_cache}
\end{figure*}

\subsection{Enabling Fast Model Inference}
\label{sec:fast_inference}

We reduce inference latency in two ways. First, we cache the visual history so that each decision processes only newly received observations rather than the entire history. Second, we reduce sequential decoding by predicting reasoning tokens in parallel and action tokens in groups. We describe these two mechanisms below.

\paragraph{Caching the visual history.}
Consecutive decisions share almost all of their historical images. We therefore place the top-down visual history first in the input and retain its visual features and model state between decisions (Fig.~\ref{fig:history_cache}). For Qwen3.5, this state consists of the key--value caches of full-attention layers and the convolution and recurrent states of GatedDeltaNet layers. 

We maintain a persistent cache containing only the top-down visual history, as illustrated in Fig.~\ref{fig:history_cache}. At each decision, we first process the newly received top-down image using this cache. We then save the resulting convolution and recurrent states and record the key--value cache length. This checkpoint captures the updated visual history before any further decision-specific inputs are processed. Next, we process the current wrist images, proprioception, and additional instruction (optional), followed by the reserved reasoning tokens when using parallel reasoning, and generate the subtask and action tokens.

After sending the predicted actions to the robot, we restore the saved convolution and recurrent states and discard all key--value entries added after the recorded length from the earlier step. This removes the effects of the decision-specific inputs and outputs while preserving the updated top-down history. The next decision appends the next top-down image to this restored cache and repeats the process. Only the fixed-size convolution and recurrent states need to be copied; the existing history key--value entries remain in place. New tokens still attend to the retained history, so their processing cost remains dependent on history length.

\paragraph{Parallel reasoning and grouped action decoding.}
Caching avoids recomputing the history, but generating output tokens one at a time still requires sequential model calls. We reduce this cost through parallel reasoning and grouped action prediction. For parallel reasoning, the reserved positions are processed together in one forward pass, as described in Section~\ref{method_reasoning}. The policy then uses their contextualized representations to predict the subtask and actions without feeding the predicted reasoning words back into the model.

For actions, we use the ordered action tokenizer
(OAT)~\citep{liu2026oatpolicy} to encode each continuous action chunk
as discrete tokens. The policy predicts these tokens in groups,
generating all tokens within a group in parallel while conditioning
on tokens from earlier groups. This reduces the number of sequential
prediction calls compared with token-by-token decoding. The OAT decoder
then reconstructs the continuous action chunk in one pass.
Specific details regarding such implementation details are shown in
Appendix~\ref{app:implementation}.

\section{Experiments}

\begin{figure}[t]
    \centering
    \setlength{\abovecaptionskip}{0pt}
    \includegraphics[width=\linewidth]{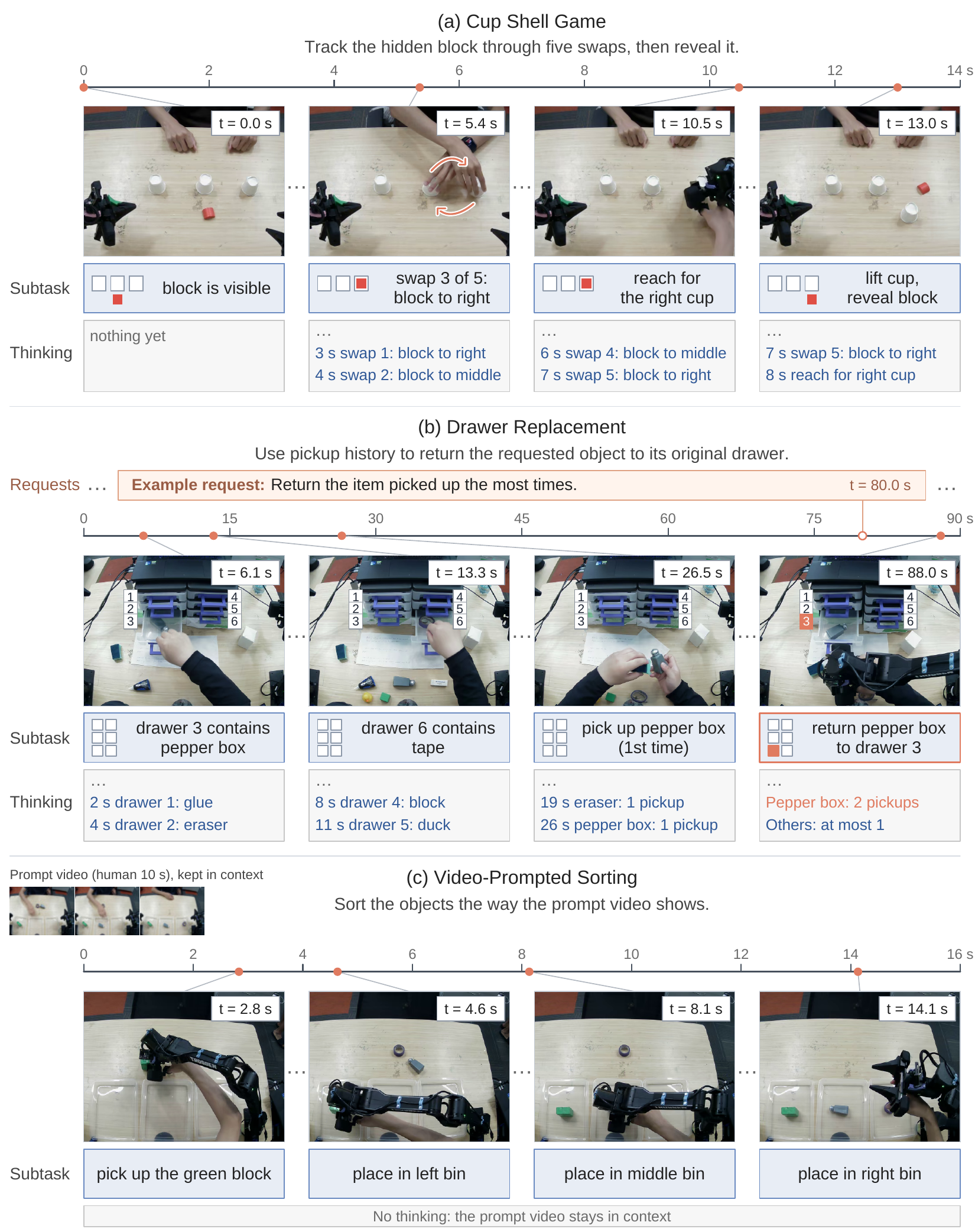}
    \vspace{-12pt}
\caption{\textbf{Real-robot tasks.} Selected demonstration frames with example subtask and reasoning annotations: (a) shell game, (b) drawer put-away, and (c) video-prompted sorting.}
    \label{fig:taskfigure}
\end{figure}

We evaluate LongContextVLA on memory-intensive tasks in both real-world and simulation environments. Our experiments address the following key research questions:

\begin{enumerate}
    \item How does LongContextVLA compare with existing approaches, and how does reasoning supervision affect task performance?
    \item What context lengths can LongContextVLA support for real-time inference speed?
    \item Can models trained to use memory contexts also use human demonstrations as visual prompts?
\end{enumerate}

To address these questions, we design two real-world memory tasks and one visual prompting task. We also evaluate memory capabilities in simulation using the RoboMME benchmark \citep{dai2026robomme}.

We compare our model against competing methods, including $\pi$0.7 \citep{pi07}, MemER \citep{sridhar2026memer}, and SimpleMemVLA \citep{yin2026simplememvla}. We also compare against the two variants of our model described in Section~\ref{method_reasoning} to evaluate the impact of reasoning supervision on model performance.  Below, we describe each task and the generalization conditions used
for evaluation. Fig.~\ref{fig:taskfigure} illustrates the task setups
and example demonstration frames.

\paragraph{Shell Game (Memory Task)}
The shell game involves three cups and a single red block. A human hides the block under the middle cup, then shuffles the cups five times. The robot must identify the cup containing the hidden block after the shuffling ends. This task spans approximately 15 seconds and requires the model to remember where the block was initially hidden and track the cup motions throughout the sequence.

\noindent\textbf{\textit{Generalization.}}
We evaluate whether the model can identify the correct cup for held-out sequences of five shuffles. We also test whether it can generalize to unseen sequences of six shuffles, despite being trained only on sequences of five. The cup-shuffle sequences used for training and evaluation are listed
in Appendix~\ref{app:cup_sequences}.

\paragraph{Drawer Task (Memory Task)}
The drawer task consists of six drawers, each containing one object. A human removes the objects, places them on the table, and uses them over a sequence of interactions. The robot is then asked to return objects to their original drawers based on their usage counts. For example, a query may ask the robot to return the item picked up most often or the item used $n$ times. When multiple objects reach the same usage count, the user specifies whether to return the item that reached that count first or last. 

For each demonstration, four such questions are asked at separate intervals. Specifically, once the human finishes interacting with the objects, the first query is issued, and the robot must return the requested item to its drawer. After the robot completes this action, a second query is issued, and the robot returns the next requested item. This process continues until four items have been returned to their drawers. The task ultimately requires remembering object-to-drawer associations while tracking counts and temporal order of the occurred events.

\noindent\textbf{\textit{Generalization.}}
We evaluate our model on 30 unseen drawer-object-query combinations. Specifically, the initial object-to-drawer arrangements are unseen in the training dataset. In each trial, the human takes the items out of the drawers and interacts with them. The robot is then given a specific query, such as returning the item that was never used.  The drawer-object configuration used for training and evaluation are listed
in Appendix~\ref{app:drawer_configurations_compact}.

\paragraph{Sorting (Visual Prompting Task)}
In this task, we use the memory context to prompt the robot with a human demonstration. The setup consists of three bins and three objects on a table. A human records a ten-second video demonstrating which bin each object should be placed in. We provide this video as the model's memory context, and the robot must use the demonstration to place each object in the correct bin.

\noindent\textbf{\textit{Generalization.}}
We evaluate whether the model can sort up to five objects using the visual prompt, despite being trained only to sort three objects.

\begin{figure}[t]
    \centering
    \setlength{\abovecaptionskip}{0pt}
    \includegraphics[width=\linewidth]{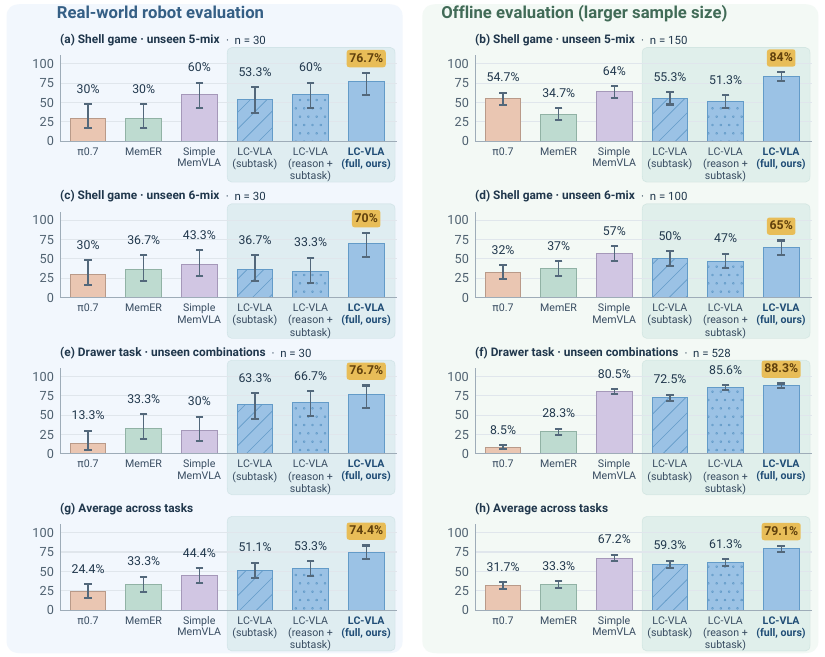}
    \vspace{-12pt}
\caption{\textbf{Main results.} We evaluate all models on the shell game task and the drawer task, both in unseen environments. The left column (a,c,e) consist of real-world robot results, while the right column consist of offline results evaluating the semantic correctness of the model (i.e. correctness of the generated subtask) and evaluated at much higher sample sizes. Overall, LC-VLA outperforms all other baselines across online and offline evaluations.}
    \label{fig:task_results}
\end{figure}

\paragraph{Evaluation}

We evaluate our models offline using recorded demos and through real-world robot experiments. Offline evaluation measures each model's ability to generate the correct subtask at critical decision points. In the shell game, we evaluate the generated subtask when the model must choose the cup containing the hidden block. In the drawer task, we evaluate the generated subtask when the model must determine which object to return. In most cases, the generated robot trajectory aligns with the generated subtask. Offline evaluation therefore measures subtask prediction accuracy, while real-world experiments assess overall task completion, including low-level action execution.

For offline evaluation of the shell game, we use 150 held-out videos of five-mix combinations and 100 held-out videos of six-mix combinations. For the drawer task, we use 58 held-out demonstrations and evaluate all valid queries at each of the four return-query points, yielding 528 test cases. At each query point, multiple questions can be valid given the interaction history and the objects remaining on the table. This allows us to construct additional test cases beyond the queries recorded in the original demonstrations.

For real-world evaluation of the shell game, we select 30 unseen combinations for each of the five-mix and six-mix conditions. For the drawer task, we select 15 unseen drawer-object configurations and evaluate two queries per configuration. Since low-level failures could compound across queries, we issue a single query per trial to simplify the evaluation. Specifically, for each drawer-object configuration, the human performs the interactions, and the robot receives one query. In a separate trial, the human repeats the same interactions, and the robot receives a different query. This process yields two trials per configuration and thus 30 trials in total. The training demonstrations contain four return queries per episode, and thus the models can still answer up to four queries at test time. We use a single query per trial here to simplify the evaluation.

\begin{figure}[]
    \centering
    \setlength{\abovecaptionskip}{0pt}
    \includegraphics[width=\linewidth]{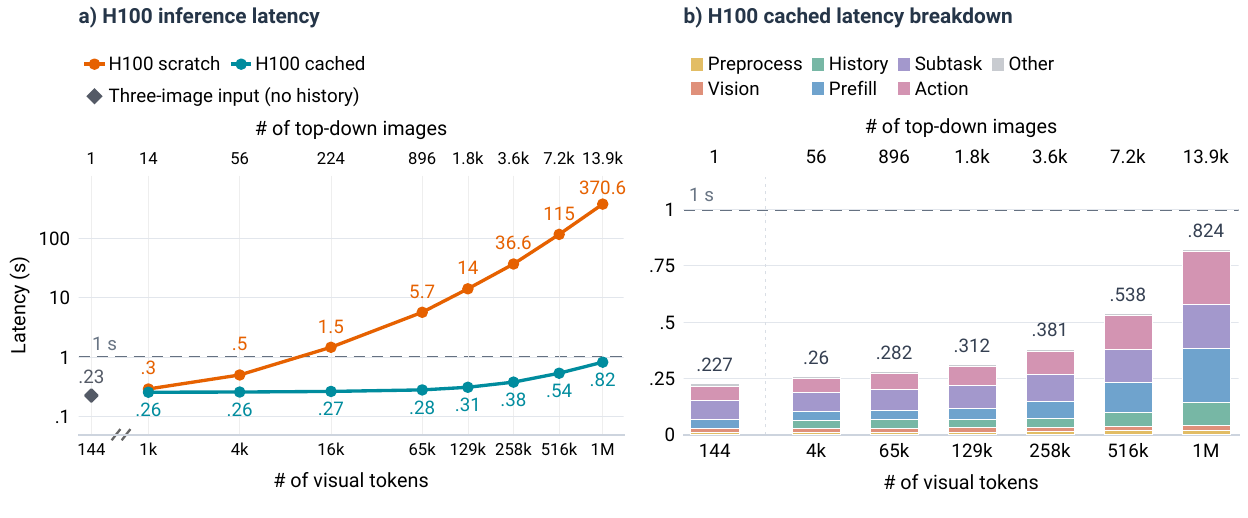}
    \vspace{-12pt}
\caption{\textbf{H100 inference latency versus visual history length.} (a) Full recomputation versus cached inference; (b) cached inference latency broken down into preprocessing, vision encoding, history update, decision prefill, subtask decoding, action decoding, and other overhead. Details of each processing stage are provided in Section~\ref{section:results} Q2. Number of top down images are computed assuming 72 tokens per image. At one million visual tokens, inference takes 0.82 seconds on a single H100 GPU, significantly below the 1 s margin.}
    \label{fig:latency}
\end{figure}

\section{Results}
\label{section:results}

\paragraph{Q1: How does LongContextVLA compare with competing approaches, and does reasoning help?}

As shown in Fig.~\ref{fig:task_results}, LC-VLA outperforms all other methods across all tasks when generalizing to unseen configurations. Averaged across the three tasks (Fig.~\ref{fig:task_results}g), LC-VLA achieves a 74.4\% success rate in real-world robot experiments. Its variants, LC-VLA (reason + subtask) and LC-VLA (subtask), rank second and third at 53.3\% and 51.1\%, respectively, followed by SimpleMemVLA (44.4\%), MemER (33.3\%), and $\pi$0.7 (24.4\%).

Comparing the LC-VLA variants, we observe that reasoning helps, with a substantially larger improvement when latent reasoning is included. Specifically, LC-VLA (reason + subtask) improves over the subtask-only variant by a modest 2.2 percentage points. With latent reasoning, the full LC-VLA model outperforms the subtask-only variant by 23.3 percentage points. One possible explanation for this substantial improvement is the additional inference computation enabled by the latent reasoning tokens.

Among the competing approaches, SimpleMemVLA scores 11.9 percentage points below LC-VLA in offline evaluation and 30 percentage points below it in real-world evaluation. During experiments, we observed that SimpleMemVLA produced more accurate subtask predictions than the other baselines, but its low-level actions were less reliable. This limitation may be related to its model design: its action expert attends to only a limited number of layers in the VLM backbone, and gradients from the action expert directly update the backbone weights. Prior work has shown that such updates can be potentially detrimental \citep{driess2025knowledgeinsulatingvisionlanguageactionmodels}.

Both $\pi$0.7 and MemER perform near chance level in the real-world shell game tasks. In the drawer task, MemER performs substantially better than $\pi$0.7, although its success rate remains low at 33.3\%. For $\pi$0.7, we suspect that its aggressive compression of visual history into 256 tokens per camera limits its ability to retain the details needed for these tasks. For MemER, we generally observed incorrect subtask predictions that led to downstream failures in low-level execution.

\paragraph{Q2: What context lengths can LongContextVLA support for real-time inference speed?}

Fig. \ref{fig:latency}a shows inference latency on a single H100 GPU. Without caching, the cost of a decision grows quickly with the visual history, reaching 1.47 s at 16k tokens and 370.6 s at 1M tokens. With our streaming cache, a decision costs 258 ms with 14 top-down images and 312 ms with 1,792 images (129k tokens, approximately 15 minutes of observation at 2 Hz). The latter is only 85 ms above the 227 ms of the history-free input, which contains one top-down image and two wrist images. Cached inference remains below 500 ms through the measured 258k-token point (3,584 images, approximately 30 minutes of observation at 2 Hz), where a decision takes 381 ms. It reaches 538 ms at 516k tokens and 824 ms at 1M tokens (approximately 1.9 hours of observation), an approximately $450\times$ speedup over full recomputation. 

Fig.~\ref{fig:latency}b breaks down the latency of a control decision into the following stages:
\begin{itemize}
    \item \textbf{Preprocessing and vision encoding:} Construct image patches, prompt tokens, and positional indices, then encode newly received images into visual features. Features from earlier observations are reused.
    \item \textbf{History update:} Process each newly completed top-down frame pair, extend the persistent history cache, and save the convolution and recurrent states (Fig. \ref{fig:history_cache}).
    \item \textbf{Decision prefill:} Process the current wrist-image features, proprioception, any additional instruction (optional), and reserved reasoning positions. These inputs attend to the cached history without recomputing earlier representations.
    \item \textbf{Subtask and action decoding:} Generate subtask text sequentially and predict action codes in groups.
    \item \textbf{Other:} Parallel reasoning readout, reconstruction of continuous actions from action codes, and residual overhead, including synchronization and cache restoration.
\end{itemize}

Preprocessing and vision encoding together take approximately 29--43 ms across the evaluated history lengths, while history update, decision prefill, and output decoding become more expensive as the history grows. At 1M tokens, subtask and action decoding account for 430 ms (52\%) of the total latency, followed by decision prefill at 238 ms and history update at 103 ms. Output decoding remains the largest component because each sequential prediction call attends over the retained history. Further reducing latency at long context lengths could therefore involve reducing the cost of accessing this history through KV-cache compaction, sparse attention, or KV-cache quantization, while evaluating their effects on task performance.

\par
\begin{wrapfigure}{R}{0.48\textwidth}
    \centering
    \setlength{\abovecaptionskip}{3pt}
    \includegraphics[width=\linewidth]{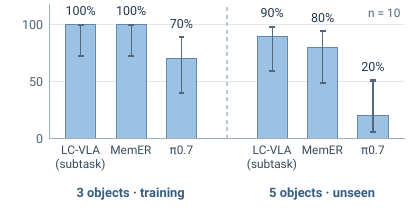}
    \caption{\textbf{Video prompting results.}
    We evaluate whether models can follow sorting rules demonstrated
    in a human video. Although trained to sort three objects,
    LongContextVLA generalizes to sorting five objects, including
    two objects unseen during training.}
    \label{fig:visual_prompt_results}
\end{wrapfigure}

\paragraph{Q3: Can models trained to use memory contexts also use human demonstrations as visual prompts?}

As shown in Fig. \ref{fig:visual_prompt_results}, our results show that the memory context can also be used to prompt robots with human demonstrations. An interesting observation is that although our model was trained to sort three objects, it generalizes to sorting five objects, two of which were completely unseen during training. Quantitatively, our LongContextVLA achieves 100\% success rate in sorting three objects (training distribution) and 90\% success rate in sorting five objects (out-of-distribution). MeMER also performs well, achieving 100\% and 80\% in similar training and unseen scenarios respectively. Pi0.7 achieves 70\% in the training setting but drops to 20\% with five objects. Despite its strong pick-and-place capabilities, it struggles to follow the demonstrated sorting assignments. Pi0.7 is inherently not a model inherently capable of understanding long-form video like Qwen, therefore its video understanding performance may be limited in comparison.

\paragraph{Simulation Results}
We also evaluate our model on the RoboMME benchmark, and the detailed results are presented in Appendix \ref{app:robomme}. In this setting, we construct reasoning labels by concatenating past subtask labels with timestamps. These reasoning labels can rather be viewed as narration, restating the subtask history without introducing information beyond the original annotations. We limit ourselves to the labels provided in the dataset to preserve the benchmark’s supervision setting and to keep the comparisons fair across other models in the RoboMME benchmark. These experiments therefore largely evaluate LongContextVLA’s ability to learn tasks that depend on visual history in simulation (aided by narration), rather than whether richer reasoning over that history improves performance.

Before discussing the results, we note an important preface regarding the RoboMME benchmark: the provided training trajectories are scripted and contain clean parametric curves and straight-line paths with limited coverage. Therefore, the benchmark is not suitable for VLAs that rely on a learned action tokenizer (e.g., our LongContextVLA) because such tokenizers will always have a trajectory reconstruction error. This reconstruction error almost always leads the robot off its demonstrated paths where the policy has little data to recover. Therefore, to combat this, we trained an action expert variant of LongContextVLA, which simply has an added action expert on top of the existing model with stop-gradient enabled following \cite{driess2025knowledgeinsulatingvisionlanguageactionmodels}. The action expert variant generates continuous actions, which do not suffer from the quantization error stemming from action tokenizers.

Our results show that LongContextVLA achieves an average success rate of 25.5\% across the 16 tasks, while the action expert variant scores 43.2\%, exceeding MemER by 0.82 percentage points. Compared to other VLA variants (excluding the agentic frameworks), our model scores the highest among the models that do not utilize a pretrained low-level policy (e.g., $\pi_{0.5}$) and do not utilize additional training data beyond the provided training dataset. Specifically, the models that score above ours include FrameSamp+Modul \citep{dai2026robomme}, T$^2$Mem \citep{liu2026t2memlearningtesttimememory}, PonderPounce \citep{choi2026ponderpounce}, SimpleMemVLA \citep{yin2026simplememvla}, and GR-SAC \citep{zhu2026grsac}. Among these, FrameSamp+Modul, T$^2$Mem, and PonderPounce utilize $\pi_{0.5}$. While SimpleMemVLA does not, the authors confirmed in private correspondence that more data beyond the training set were utilized. Considering that GR-SAC uses SimpleMemVLA as a pretrained checkpoint, this model also used extra data beyond the training set. Thus, among the models that strictly utilize the training dataset provided by RoboMME and do not utilize a pretrained low-level policy, our model achieves the highest score in the current standings in RoboMME.

\section{Conclusion and Future Work}

We presented LongContextVLA, a VLA model that can use hundreds of images of context while operating in real time. The model can also process much longer context lengths, supporting up to one million visual tokens with a latency of 0.82\,s. This context length corresponds to 13.9k images or approximately four hours of visual observations if sampled at 1\,Hz and assuming 72 tokens per image. We make these long contexts useful through reasoning supervision and enable fast inference through caching and parallel decoding of reasoning and actions. Our results show that reasoning over visual history improves generalization to unseen scenarios in challenging memory tasks. We also demonstrate that the same memory context can serve as a visual prompt, enabling the robot to infer sorting rules from a human demonstration video and apply those rules to unseen object types and numbers of objects.

Our approach has several limitations, which we leave for future work. Parallel decoding can produce jumbled reasoning text that contains correct details but lacks the coherence of autoregressively generated text. Even so, this reasoning substantially improves task performance. Improving its coherence is an interesting direction, and related work has explored approaches such as refining reasoning through repeated parallel decoding and generating it in blocks~\citep{lotus_fan2026bridginggaplatentexplicit}. Another limitation is the short duration of the tasks we explored relative to the length of context the model can process. Exploring tasks that extend over hours or days would help us understand how effectively the model uses memory at these scales. Finally, extending our approach beyond stationary tabletop tasks to mobile manipulation would be interesting, since robots moving through an environment naturally encounter greater partial observability and more varied situations that require long-context visual memory.

\section{Acknowledgments}
This work was supported by Volkswagen and ONR grant N00014-22-1-2621.

\bibliography{iclr2027_conference}
\bibliographystyle{iclr2027_conference}

\appendix
\clearpage
\section{Per-Task RoboMME Results}
\label{app:robomme}

\begin{figure}[!htb]
  \centering
  \includegraphics[width=0.92\linewidth]{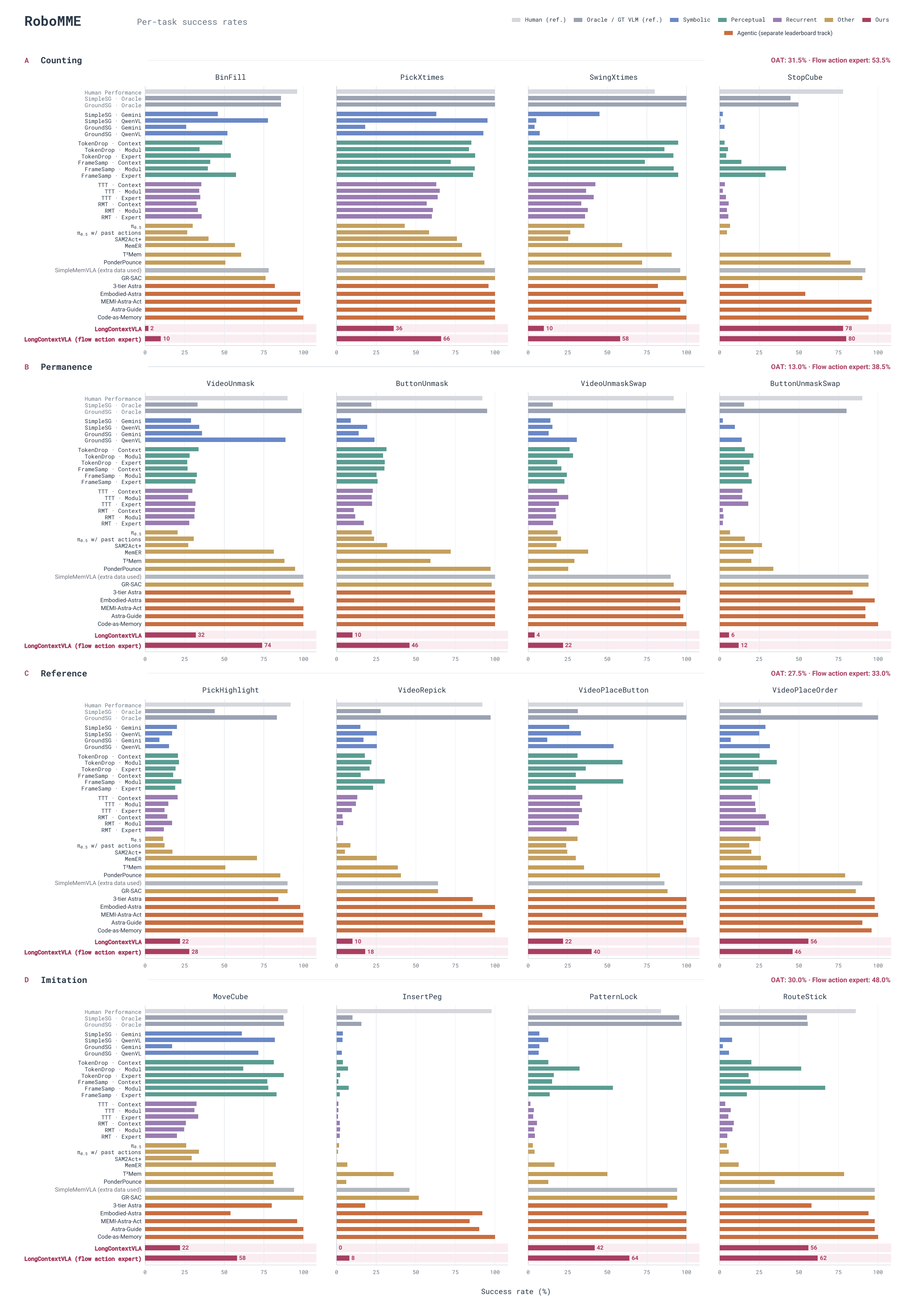}
\caption{\textbf{RoboMME per-task success rates (\%).} Each panel shows one of the sixteen tasks, grouped by memory category into rows: (A) counting, (B) permanence, (C) reference, and (D) imitation.}
  \label{fig:robomme_pertask}
\end{figure}

Fig. ~\ref{fig:robomme_pertask} reports LongContextVLA's performance across the 16 tasks in RoboMME ~\citep{dai2026robomme} along with prior baselines. All the other benchmark numbers were pulled from existing benchmark values.

\clearpage
\begingroup
\raggedbottom
\section{Shell Game Data}
\label{app:cup_sequences}
\subsection{Shell Game: Sequence Configurations}
We number the cup positions from right to left in the camera view: 1 (right), 2 (middle), and 3 (left) such that from the human's perspective the numbering is natural (increasing from left to right from the human's perspective). A sequence lists the hidden block's initial position followed by its position after each swap. Thus, five swaps give six entries and six swaps give seven; every sequence starts at position 2. Repeated entries mean that the other two cups were exchanged while the block stayed in place. The final entry identifies the correct cup.

\par\noindent\begin{minipage}{\linewidth}
\centering
\includegraphics[width=0.62\linewidth]{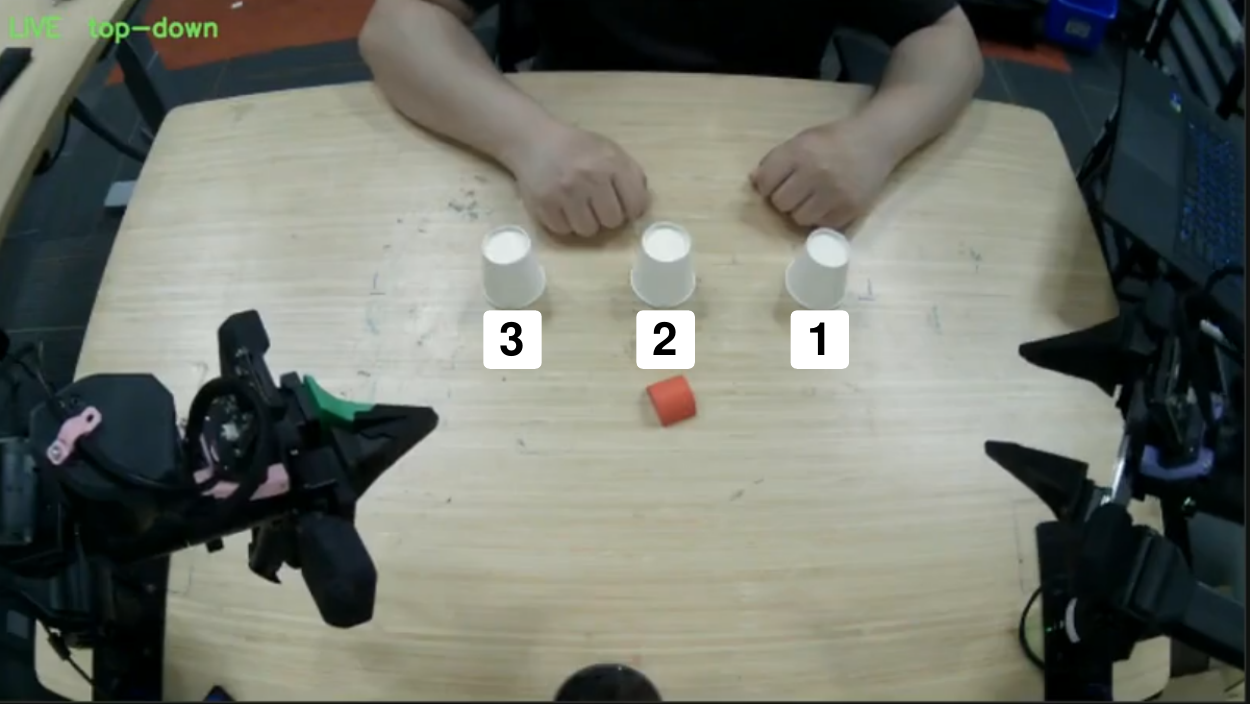}
\par\smallskip
\refstepcounter{figure}\label{fig:cup_numbering}
{\small\textbf{Figure \thefigure:} Cup-position numbering in the camera view: 1 = right, 2 = middle, 3 = left.\par}
\end{minipage}\par\smallskip
The dataset contains 92 five-swap training sequences, 150 held-out five-swap sequences (used for offline evaluations, see Section \ref{section:results}), and 100 held-out six-swap sequences (also used for offline evaluations, see Section \ref{section:results}). The two five-swap sets are disjoint. Real-robot evaluation uses 30 sequences from each corresponding offline set, listed separately below.

\par\smallskip\noindent\textbf{Five-swap training sequences (92).}\par\nobreak\smallskip
\begingroup\fontsize{9}{10.5}\selectfont
\setlength{\tabcolsep}{2pt}\renewcommand{\arraystretch}{1.12}
\par\noindent\begin{tabular*}{\linewidth}[t]{@{\extracolsep{\fill}}cccc@{}}
\toprule
$2\!\to\!1\!\to\!2\!\to\!1\!\to\!3\!\to\!2$ & $2\!\to\!1\!\to\!1\!\to\!1\!\to\!2\!\to\!3$ & $2\!\to\!2\!\to\!3\!\to\!3\!\to\!1\!\to\!1$ & $2\!\to\!3\!\to\!3\!\to\!2\!\to\!1\!\to\!2$ \\
$2\!\to\!1\!\to\!2\!\to\!1\!\to\!1\!\to\!3$ & $2\!\to\!1\!\to\!1\!\to\!1\!\to\!1\!\to\!2$ & $2\!\to\!2\!\to\!3\!\to\!3\!\to\!2\!\to\!2$ & $2\!\to\!3\!\to\!3\!\to\!2\!\to\!1\!\to\!3$ \\
$2\!\to\!1\!\to\!2\!\to\!2\!\to\!1\!\to\!2$ & $2\!\to\!1\!\to\!1\!\to\!1\!\to\!1\!\to\!3$ & $2\!\to\!2\!\to\!3\!\to\!1\!\to\!2\!\to\!1$ & $2\!\to\!3\!\to\!3\!\to\!2\!\to\!2\!\to\!1$ \\
$2\!\to\!1\!\to\!2\!\to\!2\!\to\!1\!\to\!3$ & $2\!\to\!2\!\to\!1\!\to\!2\!\to\!1\!\to\!3$ & $2\!\to\!2\!\to\!3\!\to\!1\!\to\!2\!\to\!3$ & $2\!\to\!3\!\to\!1\!\to\!2\!\to\!1\!\to\!2$ \\
$2\!\to\!1\!\to\!2\!\to\!2\!\to\!1\!\to\!1$ & $2\!\to\!2\!\to\!1\!\to\!2\!\to\!1\!\to\!1$ & $2\!\to\!2\!\to\!3\!\to\!1\!\to\!3\!\to\!3$ & $2\!\to\!3\!\to\!1\!\to\!2\!\to\!2\!\to\!2$ \\
$2\!\to\!1\!\to\!2\!\to\!2\!\to\!2\!\to\!1$ & $2\!\to\!2\!\to\!1\!\to\!2\!\to\!2\!\to\!2$ & $2\!\to\!2\!\to\!3\!\to\!1\!\to\!3\!\to\!1$ & $2\!\to\!3\!\to\!1\!\to\!2\!\to\!3\!\to\!1$ \\
$2\!\to\!1\!\to\!2\!\to\!3\!\to\!1\!\to\!2$ & $2\!\to\!2\!\to\!1\!\to\!3\!\to\!3\!\to\!3$ & $2\!\to\!2\!\to\!3\!\to\!1\!\to\!3\!\to\!2$ & $2\!\to\!3\!\to\!1\!\to\!3\!\to\!3\!\to\!2$ \\
$2\!\to\!1\!\to\!2\!\to\!3\!\to\!1\!\to\!1$ & $2\!\to\!2\!\to\!1\!\to\!3\!\to\!3\!\to\!2$ & $2\!\to\!2\!\to\!3\!\to\!1\!\to\!1\!\to\!2$ & $2\!\to\!3\!\to\!1\!\to\!3\!\to\!1\!\to\!2$ \\
$2\!\to\!1\!\to\!3\!\to\!1\!\to\!2\!\to\!3$ & $2\!\to\!2\!\to\!1\!\to\!3\!\to\!1\!\to\!3$ & $2\!\to\!2\!\to\!3\!\to\!1\!\to\!1\!\to\!3$ & $2\!\to\!3\!\to\!1\!\to\!3\!\to\!1\!\to\!1$ \\
$2\!\to\!1\!\to\!3\!\to\!1\!\to\!3\!\to\!1$ & $2\!\to\!2\!\to\!1\!\to\!1\!\to\!2\!\to\!1$ & $2\!\to\!2\!\to\!3\!\to\!1\!\to\!1\!\to\!1$ & $2\!\to\!3\!\to\!1\!\to\!3\!\to\!2\!\to\!3$ \\
$2\!\to\!1\!\to\!3\!\to\!2\!\to\!1\!\to\!3$ & $2\!\to\!2\!\to\!1\!\to\!1\!\to\!2\!\to\!2$ & $2\!\to\!2\!\to\!3\!\to\!2\!\to\!1\!\to\!3$ & $2\!\to\!3\!\to\!1\!\to\!1\!\to\!2\!\to\!1$ \\
$2\!\to\!1\!\to\!3\!\to\!2\!\to\!2\!\to\!1$ & $2\!\to\!2\!\to\!1\!\to\!1\!\to\!1\!\to\!1$ & $2\!\to\!2\!\to\!3\!\to\!2\!\to\!2\!\to\!1$ & $2\!\to\!3\!\to\!1\!\to\!1\!\to\!2\!\to\!2$ \\
$2\!\to\!1\!\to\!3\!\to\!2\!\to\!3\!\to\!1$ & $2\!\to\!2\!\to\!2\!\to\!1\!\to\!3\!\to\!2$ & $2\!\to\!2\!\to\!3\!\to\!2\!\to\!2\!\to\!2$ & $2\!\to\!3\!\to\!1\!\to\!1\!\to\!2\!\to\!3$ \\
$2\!\to\!1\!\to\!3\!\to\!2\!\to\!3\!\to\!2$ & $2\!\to\!2\!\to\!2\!\to\!2\!\to\!2\!\to\!3$ & $2\!\to\!2\!\to\!3\!\to\!2\!\to\!3\!\to\!1$ & $2\!\to\!3\!\to\!1\!\to\!1\!\to\!3\!\to\!1$ \\
$2\!\to\!1\!\to\!1\!\to\!2\!\to\!1\!\to\!2$ & $2\!\to\!2\!\to\!2\!\to\!2\!\to\!3\!\to\!3$ & $2\!\to\!3\!\to\!3\!\to\!3\!\to\!3\!\to\!3$ & $2\!\to\!3\!\to\!1\!\to\!1\!\to\!1\!\to\!3$ \\
$2\!\to\!1\!\to\!1\!\to\!2\!\to\!1\!\to\!3$ & $2\!\to\!2\!\to\!2\!\to\!2\!\to\!3\!\to\!2$ & $2\!\to\!3\!\to\!3\!\to\!3\!\to\!3\!\to\!2$ & $2\!\to\!3\!\to\!2\!\to\!1\!\to\!3\!\to\!2$ \\
$2\!\to\!1\!\to\!1\!\to\!2\!\to\!3\!\to\!3$ & $2\!\to\!2\!\to\!2\!\to\!3\!\to\!3\!\to\!1$ & $2\!\to\!3\!\to\!3\!\to\!3\!\to\!1\!\to\!1$ & $2\!\to\!3\!\to\!2\!\to\!1\!\to\!1\!\to\!2$ \\
$2\!\to\!1\!\to\!1\!\to\!2\!\to\!3\!\to\!1$ & $2\!\to\!2\!\to\!2\!\to\!3\!\to\!3\!\to\!2$ & $2\!\to\!3\!\to\!3\!\to\!3\!\to\!2\!\to\!1$ & $2\!\to\!3\!\to\!2\!\to\!1\!\to\!1\!\to\!3$ \\
$2\!\to\!1\!\to\!1\!\to\!3\!\to\!3\!\to\!2$ & $2\!\to\!2\!\to\!2\!\to\!3\!\to\!1\!\to\!3$ & $2\!\to\!3\!\to\!3\!\to\!1\!\to\!2\!\to\!3$ & $2\!\to\!3\!\to\!2\!\to\!2\!\to\!2\!\to\!1$ \\
$2\!\to\!1\!\to\!1\!\to\!3\!\to\!1\!\to\!2$ & $2\!\to\!2\!\to\!2\!\to\!3\!\to\!1\!\to\!1$ & $2\!\to\!3\!\to\!3\!\to\!1\!\to\!3\!\to\!3$ & $2\!\to\!3\!\to\!2\!\to\!2\!\to\!2\!\to\!2$ \\
$2\!\to\!1\!\to\!1\!\to\!3\!\to\!2\!\to\!1$ & $2\!\to\!2\!\to\!2\!\to\!3\!\to\!2\!\to\!1$ & $2\!\to\!3\!\to\!3\!\to\!1\!\to\!3\!\to\!1$ & $2\!\to\!3\!\to\!2\!\to\!2\!\to\!2\!\to\!3$ \\
$2\!\to\!1\!\to\!1\!\to\!3\!\to\!2\!\to\!2$ & $2\!\to\!2\!\to\!2\!\to\!3\!\to\!2\!\to\!2$ & $2\!\to\!3\!\to\!3\!\to\!1\!\to\!3\!\to\!2$ & $2\!\to\!3\!\to\!2\!\to\!3\!\to\!3\!\to\!3$ \\
$2\!\to\!1\!\to\!1\!\to\!3\!\to\!2\!\to\!3$ & $2\!\to\!2\!\to\!3\!\to\!3\!\to\!3\!\to\!1$ & $2\!\to\!3\!\to\!3\!\to\!1\!\to\!1\!\to\!1$ & $2\!\to\!3\!\to\!2\!\to\!3\!\to\!2\!\to\!2$ \\
\bottomrule\end{tabular*}\par\endgroup

\clearpage\subsection*{Five-Swap Offline Evaluation}
The following 150 five-swap sequences do not appear in the training set. Each displayed column is an independent list, read from top to bottom.

\begingroup\fontsize{9}{10.5}\selectfont
\setlength{\tabcolsep}{2pt}\renewcommand{\arraystretch}{1.12}
\par\noindent\begin{tabular*}{\linewidth}[t]{@{\extracolsep{\fill}}cccc@{}}
\toprule
$2\!\to\!3\!\to\!2\!\to\!3\!\to\!2\!\to\!3$ & $2\!\to\!3\!\to\!1\!\to\!2\!\to\!3\!\to\!2$ & $2\!\to\!1\!\to\!1\!\to\!2\!\to\!2\!\to\!3$ & $2\!\to\!3\!\to\!1\!\to\!2\!\to\!1\!\to\!1$ \\
$2\!\to\!3\!\to\!2\!\to\!2\!\to\!1\!\to\!3$ & $2\!\to\!3\!\to\!1\!\to\!2\!\to\!3\!\to\!3$ & $2\!\to\!1\!\to\!3\!\to\!2\!\to\!3\!\to\!3$ & $2\!\to\!3\!\to\!3\!\to\!2\!\to\!2\!\to\!3$ \\
$2\!\to\!3\!\to\!1\!\to\!1\!\to\!3\!\to\!3$ & $2\!\to\!3\!\to\!1\!\to\!2\!\to\!2\!\to\!1$ & $2\!\to\!1\!\to\!3\!\to\!2\!\to\!2\!\to\!2$ & $2\!\to\!3\!\to\!3\!\to\!1\!\to\!1\!\to\!3$ \\
$2\!\to\!3\!\to\!1\!\to\!2\!\to\!2\!\to\!3$ & $2\!\to\!3\!\to\!1\!\to\!2\!\to\!1\!\to\!3$ & $2\!\to\!1\!\to\!3\!\to\!2\!\to\!1\!\to\!2$ & $2\!\to\!3\!\to\!3\!\to\!1\!\to\!2\!\to\!1$ \\
$2\!\to\!3\!\to\!3\!\to\!1\!\to\!1\!\to\!2$ & $2\!\to\!3\!\to\!3\!\to\!2\!\to\!3\!\to\!2$ & $2\!\to\!1\!\to\!3\!\to\!1\!\to\!1\!\to\!1$ & $2\!\to\!2\!\to\!3\!\to\!2\!\to\!2\!\to\!3$ \\
$2\!\to\!2\!\to\!3\!\to\!2\!\to\!3\!\to\!2$ & $2\!\to\!3\!\to\!3\!\to\!2\!\to\!3\!\to\!1$ & $2\!\to\!1\!\to\!3\!\to\!1\!\to\!3\!\to\!2$ & $2\!\to\!2\!\to\!3\!\to\!3\!\to\!2\!\to\!3$ \\
$2\!\to\!2\!\to\!3\!\to\!1\!\to\!2\!\to\!2$ & $2\!\to\!3\!\to\!3\!\to\!2\!\to\!2\!\to\!2$ & $2\!\to\!1\!\to\!3\!\to\!3\!\to\!2\!\to\!2$ & $2\!\to\!2\!\to\!3\!\to\!3\!\to\!1\!\to\!3$ \\
$2\!\to\!2\!\to\!2\!\to\!3\!\to\!1\!\to\!2$ & $2\!\to\!3\!\to\!3\!\to\!2\!\to\!1\!\to\!1$ & $2\!\to\!1\!\to\!3\!\to\!3\!\to\!2\!\to\!1$ & $2\!\to\!2\!\to\!3\!\to\!3\!\to\!1\!\to\!2$ \\
$2\!\to\!2\!\to\!2\!\to\!1\!\to\!3\!\to\!1$ & $2\!\to\!3\!\to\!3\!\to\!1\!\to\!2\!\to\!2$ & $2\!\to\!1\!\to\!3\!\to\!3\!\to\!1\!\to\!2$ & $2\!\to\!2\!\to\!2\!\to\!3\!\to\!2\!\to\!3$ \\
$2\!\to\!2\!\to\!1\!\to\!3\!\to\!2\!\to\!1$ & $2\!\to\!3\!\to\!3\!\to\!3\!\to\!2\!\to\!3$ & $2\!\to\!1\!\to\!3\!\to\!3\!\to\!3\!\to\!2$ & $2\!\to\!2\!\to\!2\!\to\!3\!\to\!3\!\to\!3$ \\
$2\!\to\!1\!\to\!1\!\to\!1\!\to\!1\!\to\!1$ & $2\!\to\!3\!\to\!3\!\to\!3\!\to\!1\!\to\!3$ & $2\!\to\!1\!\to\!3\!\to\!3\!\to\!3\!\to\!1$ & $2\!\to\!2\!\to\!2\!\to\!2\!\to\!1\!\to\!1$ \\
$2\!\to\!1\!\to\!1\!\to\!3\!\to\!3\!\to\!1$ & $2\!\to\!3\!\to\!3\!\to\!3\!\to\!1\!\to\!2$ & $2\!\to\!1\!\to\!3\!\to\!3\!\to\!3\!\to\!3$ & $2\!\to\!2\!\to\!2\!\to\!1\!\to\!1\!\to\!2$ \\
$2\!\to\!1\!\to\!3\!\to\!2\!\to\!1\!\to\!1$ & $2\!\to\!3\!\to\!3\!\to\!3\!\to\!3\!\to\!1$ & $2\!\to\!1\!\to\!2\!\to\!3\!\to\!2\!\to\!3$ & $2\!\to\!2\!\to\!2\!\to\!1\!\to\!2\!\to\!2$ \\
$2\!\to\!1\!\to\!3\!\to\!3\!\to\!1\!\to\!3$ & $2\!\to\!2\!\to\!3\!\to\!2\!\to\!3\!\to\!3$ & $2\!\to\!1\!\to\!2\!\to\!3\!\to\!2\!\to\!1$ & $2\!\to\!2\!\to\!2\!\to\!1\!\to\!2\!\to\!1$ \\
$2\!\to\!1\!\to\!2\!\to\!2\!\to\!2\!\to\!2$ & $2\!\to\!2\!\to\!3\!\to\!2\!\to\!1\!\to\!1$ & $2\!\to\!1\!\to\!2\!\to\!3\!\to\!3\!\to\!2$ & $2\!\to\!2\!\to\!1\!\to\!1\!\to\!1\!\to\!2$ \\
$2\!\to\!3\!\to\!2\!\to\!3\!\to\!3\!\to\!1$ & $2\!\to\!2\!\to\!3\!\to\!3\!\to\!2\!\to\!1$ & $2\!\to\!1\!\to\!2\!\to\!2\!\to\!3\!\to\!2$ & $2\!\to\!2\!\to\!1\!\to\!1\!\to\!3\!\to\!3$ \\
$2\!\to\!3\!\to\!2\!\to\!1\!\to\!2\!\to\!3$ & $2\!\to\!2\!\to\!3\!\to\!3\!\to\!3\!\to\!3$ & $2\!\to\!1\!\to\!2\!\to\!2\!\to\!3\!\to\!1$ & $2\!\to\!2\!\to\!1\!\to\!1\!\to\!2\!\to\!3$ \\
$2\!\to\!3\!\to\!1\!\to\!3\!\to\!1\!\to\!3$ & $2\!\to\!2\!\to\!2\!\to\!2\!\to\!3\!\to\!1$ & $2\!\to\!1\!\to\!2\!\to\!2\!\to\!3\!\to\!3$ & $2\!\to\!2\!\to\!1\!\to\!3\!\to\!2\!\to\!3$ \\
$2\!\to\!3\!\to\!3\!\to\!2\!\to\!3\!\to\!3$ & $2\!\to\!2\!\to\!2\!\to\!2\!\to\!1\!\to\!3$ & $2\!\to\!1\!\to\!2\!\to\!2\!\to\!2\!\to\!3$ & $2\!\to\!2\!\to\!1\!\to\!3\!\to\!2\!\to\!2$ \\
$2\!\to\!3\!\to\!3\!\to\!3\!\to\!2\!\to\!2$ & $2\!\to\!2\!\to\!2\!\to\!2\!\to\!1\!\to\!2$ & $2\!\to\!1\!\to\!2\!\to\!1\!\to\!1\!\to\!1$ & $2\!\to\!2\!\to\!1\!\to\!3\!\to\!1\!\to\!2$ \\
$2\!\to\!2\!\to\!3\!\to\!2\!\to\!1\!\to\!2$ & $2\!\to\!2\!\to\!2\!\to\!1\!\to\!1\!\to\!1$ & $2\!\to\!1\!\to\!2\!\to\!1\!\to\!3\!\to\!1$ & $2\!\to\!2\!\to\!1\!\to\!2\!\to\!2\!\to\!3$ \\
$2\!\to\!2\!\to\!3\!\to\!3\!\to\!3\!\to\!2$ & $2\!\to\!2\!\to\!2\!\to\!1\!\to\!1\!\to\!3$ & $2\!\to\!1\!\to\!2\!\to\!1\!\to\!3\!\to\!3$ & $2\!\to\!2\!\to\!1\!\to\!2\!\to\!2\!\to\!1$ \\
$2\!\to\!2\!\to\!2\!\to\!2\!\to\!2\!\to\!2$ & $2\!\to\!2\!\to\!2\!\to\!1\!\to\!3\!\to\!3$ & $2\!\to\!1\!\to\!2\!\to\!1\!\to\!2\!\to\!3$ & $2\!\to\!1\!\to\!1\!\to\!3\!\to\!1\!\to\!1$ \\
$2\!\to\!2\!\to\!1\!\to\!1\!\to\!3\!\to\!1$ & $2\!\to\!2\!\to\!2\!\to\!1\!\to\!2\!\to\!3$ & $2\!\to\!1\!\to\!2\!\to\!1\!\to\!2\!\to\!1$ & $2\!\to\!1\!\to\!1\!\to\!2\!\to\!2\!\to\!2$ \\
$2\!\to\!2\!\to\!1\!\to\!2\!\to\!3\!\to\!1$ & $2\!\to\!2\!\to\!1\!\to\!1\!\to\!1\!\to\!3$ & $2\!\to\!3\!\to\!2\!\to\!3\!\to\!1\!\to\!1$ & $2\!\to\!1\!\to\!1\!\to\!2\!\to\!2\!\to\!1$ \\
$2\!\to\!1\!\to\!1\!\to\!1\!\to\!2\!\to\!1$ & $2\!\to\!2\!\to\!1\!\to\!1\!\to\!3\!\to\!2$ & $2\!\to\!3\!\to\!2\!\to\!3\!\to\!1\!\to\!3$ & $2\!\to\!1\!\to\!3\!\to\!2\!\to\!2\!\to\!3$ \\
$2\!\to\!1\!\to\!1\!\to\!2\!\to\!1\!\to\!1$ & $2\!\to\!2\!\to\!1\!\to\!3\!\to\!1\!\to\!1$ & $2\!\to\!3\!\to\!2\!\to\!3\!\to\!1\!\to\!2$ & $2\!\to\!1\!\to\!3\!\to\!1\!\to\!1\!\to\!3$ \\
$2\!\to\!1\!\to\!3\!\to\!1\!\to\!3\!\to\!3$ & $2\!\to\!2\!\to\!1\!\to\!3\!\to\!3\!\to\!1$ & $2\!\to\!3\!\to\!2\!\to\!2\!\to\!3\!\to\!2$ & $2\!\to\!1\!\to\!3\!\to\!1\!\to\!1\!\to\!2$ \\
$2\!\to\!1\!\to\!2\!\to\!3\!\to\!1\!\to\!3$ & $2\!\to\!2\!\to\!1\!\to\!2\!\to\!3\!\to\!2$ & $2\!\to\!3\!\to\!2\!\to\!2\!\to\!3\!\to\!1$ & $2\!\to\!1\!\to\!3\!\to\!1\!\to\!2\!\to\!2$ \\
$2\!\to\!1\!\to\!2\!\to\!1\!\to\!1\!\to\!2$ & $2\!\to\!2\!\to\!1\!\to\!2\!\to\!3\!\to\!3$ & $2\!\to\!3\!\to\!2\!\to\!2\!\to\!3\!\to\!3$ & $2\!\to\!1\!\to\!3\!\to\!1\!\to\!2\!\to\!1$ \\
$2\!\to\!3\!\to\!2\!\to\!3\!\to\!2\!\to\!1$ & $2\!\to\!2\!\to\!1\!\to\!2\!\to\!1\!\to\!2$ & $2\!\to\!3\!\to\!2\!\to\!2\!\to\!1\!\to\!1$ & $2\!\to\!1\!\to\!3\!\to\!3\!\to\!2\!\to\!3$ \\
$2\!\to\!3\!\to\!2\!\to\!3\!\to\!3\!\to\!2$ & $2\!\to\!1\!\to\!1\!\to\!1\!\to\!3\!\to\!2$ & $2\!\to\!3\!\to\!2\!\to\!2\!\to\!1\!\to\!2$ & $2\!\to\!1\!\to\!3\!\to\!3\!\to\!1\!\to\!1$ \\
$2\!\to\!3\!\to\!2\!\to\!1\!\to\!3\!\to\!1$ & $2\!\to\!1\!\to\!1\!\to\!1\!\to\!3\!\to\!1$ & $2\!\to\!3\!\to\!2\!\to\!1\!\to\!1\!\to\!1$ & $2\!\to\!1\!\to\!2\!\to\!3\!\to\!2\!\to\!2$ \\
$2\!\to\!3\!\to\!2\!\to\!1\!\to\!2\!\to\!1$ & $2\!\to\!1\!\to\!1\!\to\!1\!\to\!3\!\to\!3$ & $2\!\to\!3\!\to\!2\!\to\!1\!\to\!3\!\to\!3$ & $2\!\to\!1\!\to\!2\!\to\!3\!\to\!3\!\to\!1$ \\
$2\!\to\!3\!\to\!1\!\to\!1\!\to\!1\!\to\!1$ & $2\!\to\!1\!\to\!1\!\to\!1\!\to\!2\!\to\!2$ & $2\!\to\!3\!\to\!2\!\to\!1\!\to\!2\!\to\!2$ & $2\!\to\!1\!\to\!2\!\to\!3\!\to\!3\!\to\!3$ \\
$2\!\to\!3\!\to\!1\!\to\!1\!\to\!3\!\to\!2$ & $2\!\to\!1\!\to\!1\!\to\!3\!\to\!1\!\to\!3$ & $2\!\to\!3\!\to\!1\!\to\!1\!\to\!1\!\to\!2$ & $2\!\to\!1\!\to\!2\!\to\!1\!\to\!2\!\to\!2$ \\
$2\!\to\!3\!\to\!1\!\to\!3\!\to\!2\!\to\!2$ & $2\!\to\!1\!\to\!1\!\to\!3\!\to\!3\!\to\!3$ & $2\!\to\!3\!\to\!1\!\to\!3\!\to\!2\!\to\!1$ &  \\
$2\!\to\!3\!\to\!1\!\to\!3\!\to\!3\!\to\!1$ & $2\!\to\!1\!\to\!1\!\to\!2\!\to\!3\!\to\!2$ & $2\!\to\!3\!\to\!1\!\to\!3\!\to\!3\!\to\!3$ &  \\
\bottomrule\end{tabular*}\par\endgroup

\clearpage\subsection*{Six-Swap Offline and Real-Robot Evaluation}
All training sequences contain five swaps. The following 100 six-swap sequences evaluate generalization to a longer shuffle sequence.

\par\smallskip\noindent\textbf{Six-swap offline sequences (100).}\par\nobreak\smallskip
\begingroup\fontsize{9}{10.5}\selectfont
\setlength{\tabcolsep}{2pt}\renewcommand{\arraystretch}{1.12}
\par\noindent\begin{tabular*}{\linewidth}[t]{@{\extracolsep{\fill}}cccc@{}}
\toprule
$2\!\to\!3\!\to\!2\!\to\!1\!\to\!3\!\to\!2\!\to\!1$ & $2\!\to\!1\!\to\!1\!\to\!1\!\to\!2\!\to\!2\!\to\!1$ & $2\!\to\!1\!\to\!3\!\to\!1\!\to\!1\!\to\!3\!\to\!1$ & $2\!\to\!2\!\to\!3\!\to\!1\!\to\!2\!\to\!1\!\to\!2$ \\
$2\!\to\!3\!\to\!3\!\to\!2\!\to\!1\!\to\!1\!\to\!3$ & $2\!\to\!1\!\to\!2\!\to\!1\!\to\!1\!\to\!1\!\to\!3$ & $2\!\to\!3\!\to\!1\!\to\!2\!\to\!2\!\to\!2\!\to\!2$ & $2\!\to\!1\!\to\!2\!\to\!2\!\to\!1\!\to\!1\!\to\!3$ \\
$2\!\to\!3\!\to\!1\!\to\!3\!\to\!2\!\to\!2\!\to\!1$ & $2\!\to\!1\!\to\!2\!\to\!3\!\to\!2\!\to\!1\!\to\!2$ & $2\!\to\!1\!\to\!1\!\to\!3\!\to\!1\!\to\!2\!\to\!1$ & $2\!\to\!3\!\to\!3\!\to\!1\!\to\!3\!\to\!2\!\to\!3$ \\
$2\!\to\!3\!\to\!2\!\to\!1\!\to\!1\!\to\!3\!\to\!2$ & $2\!\to\!1\!\to\!3\!\to\!2\!\to\!2\!\to\!1\!\to\!3$ & $2\!\to\!2\!\to\!1\!\to\!3\!\to\!1\!\to\!3\!\to\!1$ & $2\!\to\!3\!\to\!2\!\to\!1\!\to\!2\!\to\!3\!\to\!3$ \\
$2\!\to\!3\!\to\!1\!\to\!2\!\to\!3\!\to\!1\!\to\!2$ & $2\!\to\!1\!\to\!3\!\to\!3\!\to\!3\!\to\!3\!\to\!1$ & $2\!\to\!2\!\to\!1\!\to\!3\!\to\!3\!\to\!2\!\to\!1$ & $2\!\to\!1\!\to\!3\!\to\!1\!\to\!1\!\to\!2\!\to\!1$ \\
$2\!\to\!2\!\to\!3\!\to\!3\!\to\!1\!\to\!2\!\to\!3$ & $2\!\to\!2\!\to\!2\!\to\!2\!\to\!1\!\to\!1\!\to\!1$ & $2\!\to\!3\!\to\!3\!\to\!1\!\to\!1\!\to\!2\!\to\!2$ & $2\!\to\!3\!\to\!1\!\to\!2\!\to\!2\!\to\!2\!\to\!1$ \\
$2\!\to\!2\!\to\!1\!\to\!3\!\to\!1\!\to\!3\!\to\!2$ & $2\!\to\!3\!\to\!1\!\to\!1\!\to\!3\!\to\!1\!\to\!2$ & $2\!\to\!2\!\to\!2\!\to\!1\!\to\!2\!\to\!1\!\to\!3$ & $2\!\to\!1\!\to\!1\!\to\!2\!\to\!2\!\to\!1\!\to\!3$ \\
$2\!\to\!2\!\to\!3\!\to\!1\!\to\!3\!\to\!1\!\to\!2$ & $2\!\to\!1\!\to\!2\!\to\!2\!\to\!3\!\to\!2\!\to\!2$ & $2\!\to\!1\!\to\!1\!\to\!1\!\to\!3\!\to\!1\!\to\!2$ & $2\!\to\!3\!\to\!1\!\to\!3\!\to\!2\!\to\!2\!\to\!2$ \\
$2\!\to\!2\!\to\!1\!\to\!2\!\to\!3\!\to\!3\!\to\!1$ & $2\!\to\!3\!\to\!1\!\to\!2\!\to\!2\!\to\!2\!\to\!3$ & $2\!\to\!1\!\to\!2\!\to\!2\!\to\!2\!\to\!3\!\to\!3$ & $2\!\to\!3\!\to\!2\!\to\!3\!\to\!3\!\to\!1\!\to\!2$ \\
$2\!\to\!2\!\to\!1\!\to\!1\!\to\!3\!\to\!2\!\to\!3$ & $2\!\to\!2\!\to\!3\!\to\!1\!\to\!2\!\to\!2\!\to\!3$ & $2\!\to\!2\!\to\!1\!\to\!1\!\to\!1\!\to\!2\!\to\!1$ & $2\!\to\!3\!\to\!3\!\to\!3\!\to\!1\!\to\!3\!\to\!3$ \\
$2\!\to\!1\!\to\!2\!\to\!3\!\to\!1\!\to\!3\!\to\!2$ & $2\!\to\!3\!\to\!1\!\to\!1\!\to\!2\!\to\!1\!\to\!3$ & $2\!\to\!1\!\to\!3\!\to\!1\!\to\!3\!\to\!2\!\to\!3$ & $2\!\to\!1\!\to\!2\!\to\!3\!\to\!2\!\to\!3\!\to\!2$ \\
$2\!\to\!1\!\to\!3\!\to\!1\!\to\!2\!\to\!3\!\to\!1$ & $2\!\to\!3\!\to\!2\!\to\!1\!\to\!2\!\to\!3\!\to\!1$ & $2\!\to\!3\!\to\!3\!\to\!1\!\to\!2\!\to\!3\!\to\!2$ & $2\!\to\!3\!\to\!1\!\to\!1\!\to\!2\!\to\!3\!\to\!2$ \\
$2\!\to\!1\!\to\!2\!\to\!1\!\to\!3\!\to\!2\!\to\!3$ & $2\!\to\!3\!\to\!3\!\to\!1\!\to\!1\!\to\!1\!\to\!1$ & $2\!\to\!1\!\to\!1\!\to\!3\!\to\!1\!\to\!1\!\to\!3$ & $2\!\to\!1\!\to\!1\!\to\!3\!\to\!1\!\to\!3\!\to\!1$ \\
$2\!\to\!1\!\to\!1\!\to\!2\!\to\!3\!\to\!3\!\to\!2$ & $2\!\to\!1\!\to\!1\!\to\!2\!\to\!3\!\to\!1\!\to\!3$ & $2\!\to\!3\!\to\!1\!\to\!1\!\to\!2\!\to\!3\!\to\!3$ & $2\!\to\!3\!\to\!2\!\to\!3\!\to\!2\!\to\!2\!\to\!1$ \\
$2\!\to\!1\!\to\!3\!\to\!2\!\to\!3\!\to\!1\!\to\!2$ & $2\!\to\!3\!\to\!3\!\to\!2\!\to\!2\!\to\!3\!\to\!2$ & $2\!\to\!3\!\to\!2\!\to\!2\!\to\!3\!\to\!3\!\to\!2$ & $2\!\to\!1\!\to\!1\!\to\!2\!\to\!3\!\to\!3\!\to\!1$ \\
$2\!\to\!3\!\to\!1\!\to\!1\!\to\!2\!\to\!2\!\to\!1$ & $2\!\to\!2\!\to\!3\!\to\!3\!\to\!3\!\to\!3\!\to\!2$ & $2\!\to\!3\!\to\!3\!\to\!1\!\to\!3\!\to\!1\!\to\!2$ & $2\!\to\!2\!\to\!3\!\to\!2\!\to\!2\!\to\!3\!\to\!1$ \\
$2\!\to\!3\!\to\!1\!\to\!2\!\to\!1\!\to\!2\!\to\!2$ & $2\!\to\!1\!\to\!1\!\to\!2\!\to\!1\!\to\!1\!\to\!1$ & $2\!\to\!3\!\to\!3\!\to\!2\!\to\!3\!\to\!1\!\to\!3$ & $2\!\to\!1\!\to\!2\!\to\!2\!\to\!2\!\to\!1\!\to\!1$ \\
$2\!\to\!3\!\to\!2\!\to\!2\!\to\!1\!\to\!1\!\to\!1$ & $2\!\to\!2\!\to\!2\!\to\!1\!\to\!3\!\to\!2\!\to\!3$ & $2\!\to\!2\!\to\!2\!\to\!2\!\to\!3\!\to\!2\!\to\!3$ & $2\!\to\!2\!\to\!3\!\to\!2\!\to\!2\!\to\!1\!\to\!1$ \\
$2\!\to\!3\!\to\!2\!\to\!2\!\to\!2\!\to\!1\!\to\!1$ & $2\!\to\!2\!\to\!3\!\to\!1\!\to\!1\!\to\!3\!\to\!2$ & $2\!\to\!1\!\to\!3\!\to\!2\!\to\!1\!\to\!1\!\to\!2$ & $2\!\to\!1\!\to\!2\!\to\!1\!\to\!3\!\to\!3\!\to\!3$ \\
$2\!\to\!3\!\to\!2\!\to\!3\!\to\!1\!\to\!1\!\to\!3$ & $2\!\to\!1\!\to\!3\!\to\!3\!\to\!1\!\to\!3\!\to\!1$ & $2\!\to\!1\!\to\!3\!\to\!3\!\to\!2\!\to\!3\!\to\!2$ & $2\!\to\!2\!\to\!3\!\to\!3\!\to\!3\!\to\!2\!\to\!1$ \\
$2\!\to\!2\!\to\!1\!\to\!3\!\to\!2\!\to\!3\!\to\!3$ & $2\!\to\!2\!\to\!1\!\to\!1\!\to\!3\!\to\!2\!\to\!2$ & $2\!\to\!1\!\to\!3\!\to\!2\!\to\!1\!\to\!2\!\to\!1$ & $2\!\to\!3\!\to\!3\!\to\!3\!\to\!1\!\to\!3\!\to\!1$ \\
$2\!\to\!2\!\to\!1\!\to\!3\!\to\!3\!\to\!3\!\to\!3$ & $2\!\to\!1\!\to\!2\!\to\!3\!\to\!1\!\to\!1\!\to\!2$ & $2\!\to\!1\!\to\!1\!\to\!3\!\to\!1\!\to\!3\!\to\!2$ & $2\!\to\!2\!\to\!3\!\to\!2\!\to\!2\!\to\!1\!\to\!2$ \\
$2\!\to\!2\!\to\!2\!\to\!2\!\to\!1\!\to\!2\!\to\!3$ & $2\!\to\!1\!\to\!3\!\to\!1\!\to\!3\!\to\!3\!\to\!3$ & $2\!\to\!3\!\to\!3\!\to\!2\!\to\!3\!\to\!3\!\to\!3$ & $2\!\to\!2\!\to\!2\!\to\!2\!\to\!2\!\to\!2\!\to\!3$ \\
$2\!\to\!2\!\to\!2\!\to\!3\!\to\!2\!\to\!2\!\to\!2$ & $2\!\to\!3\!\to\!2\!\to\!3\!\to\!2\!\to\!1\!\to\!2$ & $2\!\to\!2\!\to\!3\!\to\!1\!\to\!3\!\to\!2\!\to\!3$ & $2\!\to\!3\!\to\!2\!\to\!2\!\to\!1\!\to\!1\!\to\!3$ \\
$2\!\to\!2\!\to\!3\!\to\!1\!\to\!2\!\to\!3\!\to\!1$ & $2\!\to\!2\!\to\!2\!\to\!1\!\to\!3\!\to\!1\!\to\!2$ & $2\!\to\!3\!\to\!3\!\to\!2\!\to\!3\!\to\!3\!\to\!1$ & $2\!\to\!3\!\to\!1\!\to\!3\!\to\!1\!\to\!3\!\to\!1$ \\
\bottomrule\end{tabular*}\par\endgroup

\par\smallskip\noindent\textbf{Real-robot sequences.}\par\nobreak\smallskip
Each real-robot list contains 30 distinct sequences drawn from the corresponding offline set. These are evaluation subsets, not additional training sequences.

\noindent\begin{minipage}[t]{0.48\linewidth}
\par\smallskip\noindent\textbf{Five swaps (30).}\par\nobreak\smallskip
\begingroup\fontsize{9}{10.5}\selectfont
\setlength{\tabcolsep}{2pt}\renewcommand{\arraystretch}{1.12}
\par\noindent\begin{tabular*}{\linewidth}[t]{@{\extracolsep{\fill}}cc@{}}
\toprule
$2\!\to\!2\!\to\!3\!\to\!2\!\to\!3\!\to\!2$ & $2\!\to\!1\!\to\!1\!\to\!1\!\to\!2\!\to\!2$ \\
$2\!\to\!1\!\to\!3\!\to\!3\!\to\!1\!\to\!3$ & $2\!\to\!1\!\to\!1\!\to\!2\!\to\!2\!\to\!3$ \\
$2\!\to\!3\!\to\!1\!\to\!3\!\to\!1\!\to\!3$ & $2\!\to\!1\!\to\!3\!\to\!1\!\to\!3\!\to\!2$ \\
$2\!\to\!3\!\to\!3\!\to\!2\!\to\!3\!\to\!3$ & $2\!\to\!1\!\to\!2\!\to\!2\!\to\!3\!\to\!1$ \\
$2\!\to\!1\!\to\!1\!\to\!1\!\to\!2\!\to\!1$ & $2\!\to\!1\!\to\!2\!\to\!1\!\to\!3\!\to\!3$ \\
$2\!\to\!1\!\to\!2\!\to\!3\!\to\!1\!\to\!3$ & $2\!\to\!3\!\to\!2\!\to\!2\!\to\!3\!\to\!3$ \\
$2\!\to\!3\!\to\!2\!\to\!1\!\to\!2\!\to\!1$ & $2\!\to\!3\!\to\!2\!\to\!2\!\to\!1\!\to\!1$ \\
$2\!\to\!3\!\to\!1\!\to\!1\!\to\!1\!\to\!1$ & $2\!\to\!3\!\to\!2\!\to\!1\!\to\!3\!\to\!3$ \\
$2\!\to\!3\!\to\!1\!\to\!1\!\to\!3\!\to\!2$ & $2\!\to\!2\!\to\!2\!\to\!3\!\to\!3\!\to\!3$ \\
$2\!\to\!3\!\to\!3\!\to\!2\!\to\!1\!\to\!1$ & $2\!\to\!2\!\to\!2\!\to\!1\!\to\!2\!\to\!2$ \\
$2\!\to\!3\!\to\!3\!\to\!3\!\to\!1\!\to\!2$ & $2\!\to\!2\!\to\!1\!\to\!3\!\to\!2\!\to\!3$ \\
$2\!\to\!2\!\to\!3\!\to\!2\!\to\!1\!\to\!1$ & $2\!\to\!2\!\to\!1\!\to\!3\!\to\!2\!\to\!2$ \\
$2\!\to\!2\!\to\!3\!\to\!3\!\to\!2\!\to\!1$ & $2\!\to\!1\!\to\!3\!\to\!1\!\to\!2\!\to\!2$ \\
$2\!\to\!2\!\to\!2\!\to\!2\!\to\!3\!\to\!1$ & $2\!\to\!1\!\to\!3\!\to\!3\!\to\!1\!\to\!1$ \\
$2\!\to\!2\!\to\!1\!\to\!2\!\to\!1\!\to\!2$ & $2\!\to\!1\!\to\!2\!\to\!3\!\to\!2\!\to\!2$ \\
\bottomrule\end{tabular*}\par\endgroup
\end{minipage}\hfill\begin{minipage}[t]{0.48\linewidth}
\par\smallskip\noindent\textbf{Six swaps (30).}\par\nobreak\smallskip
\begingroup\fontsize{9}{10.5}\selectfont
\setlength{\tabcolsep}{2pt}\renewcommand{\arraystretch}{1.12}
\par\noindent\begin{tabular*}{\linewidth}[t]{@{\extracolsep{\fill}}cc@{}}
\toprule
$2\!\to\!3\!\to\!2\!\to\!1\!\to\!3\!\to\!2\!\to\!1$ & $2\!\to\!1\!\to\!3\!\to\!1\!\to\!1\!\to\!3\!\to\!1$ \\
$2\!\to\!3\!\to\!3\!\to\!2\!\to\!1\!\to\!1\!\to\!3$ & $2\!\to\!3\!\to\!1\!\to\!2\!\to\!1\!\to\!2\!\to\!2$ \\
$2\!\to\!3\!\to\!1\!\to\!3\!\to\!2\!\to\!2\!\to\!1$ & $2\!\to\!3\!\to\!2\!\to\!2\!\to\!1\!\to\!1\!\to\!1$ \\
$2\!\to\!3\!\to\!2\!\to\!1\!\to\!1\!\to\!3\!\to\!2$ & $2\!\to\!3\!\to\!2\!\to\!2\!\to\!2\!\to\!1\!\to\!1$ \\
$2\!\to\!3\!\to\!1\!\to\!2\!\to\!3\!\to\!1\!\to\!2$ & $2\!\to\!3\!\to\!2\!\to\!3\!\to\!1\!\to\!1\!\to\!3$ \\
$2\!\to\!2\!\to\!3\!\to\!3\!\to\!1\!\to\!2\!\to\!3$ & $2\!\to\!2\!\to\!1\!\to\!3\!\to\!2\!\to\!3\!\to\!3$ \\
$2\!\to\!3\!\to\!1\!\to\!2\!\to\!2\!\to\!2\!\to\!2$ & $2\!\to\!2\!\to\!1\!\to\!3\!\to\!3\!\to\!3\!\to\!3$ \\
$2\!\to\!2\!\to\!3\!\to\!1\!\to\!3\!\to\!1\!\to\!2$ & $2\!\to\!3\!\to\!3\!\to\!1\!\to\!3\!\to\!2\!\to\!3$ \\
$2\!\to\!2\!\to\!1\!\to\!2\!\to\!3\!\to\!3\!\to\!1$ & $2\!\to\!2\!\to\!2\!\to\!3\!\to\!2\!\to\!2\!\to\!2$ \\
$2\!\to\!2\!\to\!1\!\to\!1\!\to\!3\!\to\!2\!\to\!3$ & $2\!\to\!2\!\to\!3\!\to\!1\!\to\!2\!\to\!3\!\to\!1$ \\
$2\!\to\!1\!\to\!2\!\to\!3\!\to\!1\!\to\!3\!\to\!2$ & $2\!\to\!1\!\to\!1\!\to\!1\!\to\!2\!\to\!2\!\to\!1$ \\
$2\!\to\!1\!\to\!3\!\to\!1\!\to\!2\!\to\!3\!\to\!1$ & $2\!\to\!1\!\to\!2\!\to\!1\!\to\!1\!\to\!1\!\to\!3$ \\
$2\!\to\!1\!\to\!2\!\to\!1\!\to\!3\!\to\!2\!\to\!3$ & $2\!\to\!1\!\to\!3\!\to\!3\!\to\!2\!\to\!3\!\to\!2$ \\
$2\!\to\!1\!\to\!1\!\to\!2\!\to\!3\!\to\!3\!\to\!2$ & $2\!\to\!1\!\to\!3\!\to\!2\!\to\!2\!\to\!1\!\to\!3$ \\
$2\!\to\!3\!\to\!2\!\to\!2\!\to\!3\!\to\!3\!\to\!2$ & $2\!\to\!1\!\to\!3\!\to\!3\!\to\!3\!\to\!3\!\to\!1$ \\
\bottomrule\end{tabular*}\par\endgroup
\end{minipage}\par\endgroup

\clearpage
\begingroup
\raggedbottom
\section{Drawer Data}
\label{app:drawer_configurations_compact}

This section lists the drawer configurations, human interaction sequences,
and queries used for training and evaluation. We first introduce the
drawer numbering and notation, then provide the 90 training demonstrations,
58 offline evaluation demonstrations, and 15 real-robot evaluation
configurations. Each training and offline demonstration contains four
recorded return queries. For real-robot evaluation, we use two queries
per configuration (thus totaling 30 trials), each evaluated in a separate trial.

\subsection{Drawer Numbering and Notation}

The task uses six drawers, each initially containing one object.
As shown below, drawers 1--3 form the left column and drawers 4--6
form the right column, numbered from top to bottom in the camera view.

\par\noindent\begin{minipage}{\linewidth}
\centering
\includegraphics[width=0.47\linewidth]{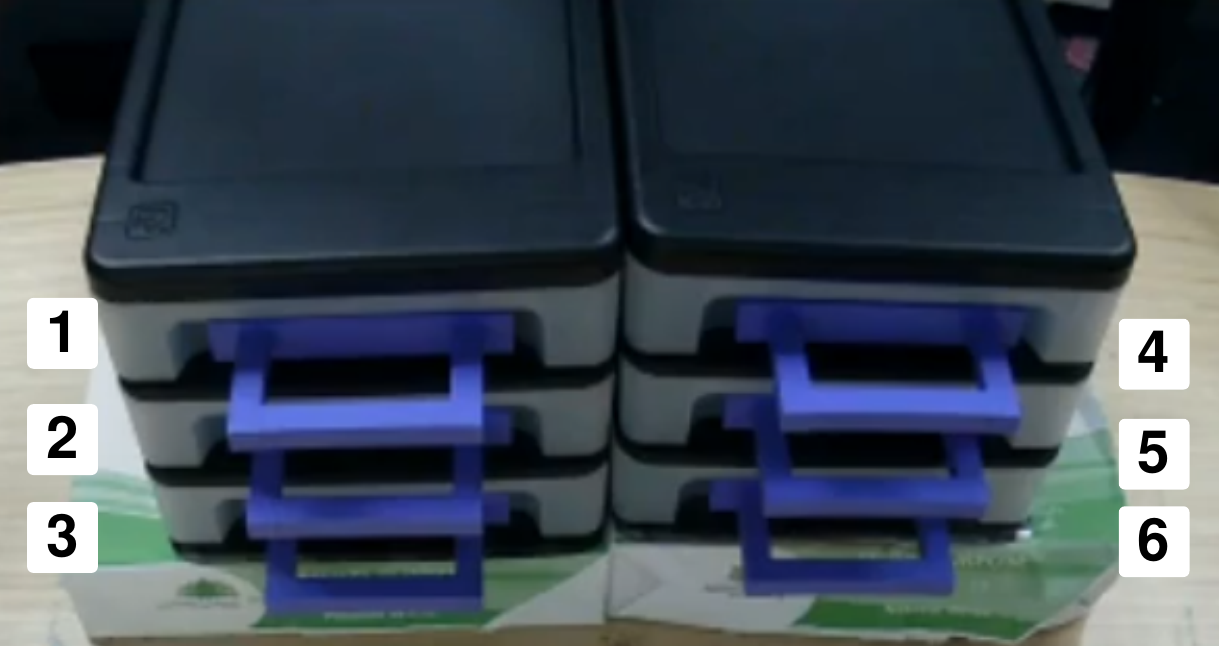}
\par\smallskip
\refstepcounter{figure}\label{fig:drawer_numbering_configurations}
{\small\textbf{Figure \thefigure:}
Drawer numbering used throughout the configuration tables.\par}
\end{minipage}\par\smallskip

Each configuration is described by three columns:
\begin{itemize}
    \item \textbf{Interactions:} the sequence of human interactions,
    listed in chronological order using the interaction codes below.
    Repeated codes indicate repeated interactions.
    \item \textbf{Drawers 1--6:} the initial object in each drawer,
    listed in drawer-number order. Objects are abbreviated as
    B (block), D (duck), E (eraser), G (glue), P (pepper box),
    and T (tape). For example, \texttt{B D E G P T} places the
    block in drawer 1 and the tape in drawer 6.
    \item \textbf{Queries:} the return requests, represented by the
    query codes below. For training and offline demonstrations,
    these are the four recorded queries in chronological order.
    For real-robot configurations, they are the two queries evaluated
    in separate trials.
\end{itemize}

Interaction and query codes are separate: a number in the
\emph{Interactions} column refers to the left-hand key below,
whereas a number in the \emph{Queries} column refers to the
right-hand key. Each query asks the robot to return the matching
object to its original drawer.

For compactness, some interaction codes are grouped into ranges.
The listed targets correspond to consecutive codes in order.
For example, codes 13 and 14 indicate wiping the block and the duck
with a sponge, respectively. ``Mime'' denotes a simulated use of
glue or tape.

\par\smallskip
\noindent
\begin{minipage}[t]{0.53\linewidth}
\small\setlength{\tabcolsep}{2pt}
\begin{tabular}{@{}p{0.13\linewidth}p{0.80\linewidth}@{}}
\toprule
Code & Interaction \\
\midrule
1 & Eraser rubs paper card. \\
2--7 & Eraser wipes B, cardboard box, D, G, P, T. \\
8 & Mime glue on underside of D. \\
9 & Mime glue repairing a tear on T. \\
10 & Mime glue sealing cardboard box. \\
11 & Mime glue sealing seam of P. \\
12 & Mime tape sealing cardboard box. \\
13--18 & Sponge wipes B, D, E, G, P, T. \\
19--24 & Towel wipes B, D, E, G, P, T. \\
\bottomrule
\end{tabular}
\end{minipage}\hfill
\begin{minipage}[t]{0.43\linewidth}
\small\setlength{\tabcolsep}{2pt}
\begin{tabular}{@{}p{0.13\linewidth}p{0.80\linewidth}@{}}
\toprule
Code & Query target \\
\midrule
1 & Exactly 1 use; first to reach 1. \\
2 & Exactly 1 use; last to reach 1. \\
3 & Exactly 2 uses; first to reach 2. \\
4 & Exactly 2 uses; last to reach 2. \\
5 & Exactly 3 uses; first to reach 3. \\
6 & Exactly 3 uses; last to reach 3. \\
7 & Never used. \\
8 & Exactly 1 use. \\
9 & Exactly 2 uses. \\
10 & Exactly 3 uses. \\
11 & Used most often. \\
\bottomrule
\end{tabular}
\end{minipage}
\par\smallskip

Usage counts increase once for each drawer object participating in
an interaction. For example, wiping the duck with the eraser counts
as one use of both objects, whereas wiping the duck with a sponge
counts only as one use of the duck. Initial removal from the drawers
and subsequent robot returns do not count as uses; auxiliary props
are not tracked. For queries specifying ``first'' or ``last,'' we
consider objects with the requested usage count at the query moment
and select the one that reached that count first or last.

The following tables list the training demonstrations, offline
demonstrations, and real-robot configurations in that order.
Each table places two configurations side by side to save space;
the left and right three-column blocks should be read independently.

\newpage
\subsection*{Training Demonstrations (90)}
The 90 training and 58 offline demonstrations have disjoint initial drawer arrangements.
\begingroup
\fontsize{9}{10.4}\selectfont
\setlength{\tabcolsep}{2pt}
\renewcommand{\arraystretch}{1.05}
\setlength{\LTleft}{0pt}\setlength{\LTright}{0pt}
\begin{longtable}{@{\extracolsep{\fill}}lll@{\hspace{12pt}}lll@{}}
\toprule
Interactions & Drawers 1--6 & Queries & Interactions & Drawers 1--6 & Queries \\
\midrule
\endfirsthead
\toprule
Interactions & Drawers 1--6 & Queries & Interactions & Drawers 1--6 & Queries \\
\midrule
\endhead
20,18,23,11,19,17,18 & G P D T E B & 10,1,7,9 & 13,20,22,6,13,13,20 & E G T B P D & 1,9,7,11 \\
8,5,19,8 & B P E D T G & 9,11,2,1 & 18,9,9,2,23 & T G E B P D & 9,2,11,7 \\
7,5,2,8 & G D E B P T & 7,10,9,2 & 23,6,24,2,18,23 & G B P E D T & 4,8,10,3 \\
14,6,23,23,13,12,13 & B D E G P T & 1,10,9,7 & 17,19,13,17,17,8,16 & B P D G T E & 10,8,4,3 \\
11,13,20,20,19,18,14 & E P T D G B & 2,7,9,10 & 11,13,2,6,19,9,11 & G T P D E B & 7,8,5,9 \\
23,7,23,8,23,18 & P T B D E G & 11,1,7,9 & 3,14,24,22,16,9 & G E T B D P & 2,1,10,9 \\
7,6,23,7,9 & T E B D G P & 6,9,5,8 & 23,5,22,2,22,2 & T P D B G E & 8,6,9,5 \\
4,2,4,19,12 & T B D P E G & 8,3,4,11 & 7,23,4,17,23,14 & D P E B G T & 11,8,3,4 \\
4,23,19,7,4,13 & E B D T G P & 2,4,11,7 & 4,24,6,24,13,9 & B P D T G E & 1,10,9,2 \\
19,9,2,19,23,9,11 & B D P G E T & 7,4,3,8 & 4,14,9,22,20,13,9 & D T B G P E & 2,5,9,7 \\
2,17,23,7,23,12 & B E T D G P & 8,4,3,10 & 2,9,7,2,8 & G B D P E T & 11,7,4,8 \\
14,18,14,13,2,9,14 & G B T P D E & 7,2,1,10 & 11,11,6,2 & T G D B E P & 10,3,8,4 \\
13,11,14,14,14,24,7 & G E P D T B & 9,2,1,11 & 19,9,4,13,9,2 & E P T D B G & 11,4,8,7 \\
18,21,24,6,4 & D E G B T P & 11,1,9,2 & 24,24,18,14,2,6 & G E T P B D & 2,7,11,9 \\
6,13,8,20,17,20,5 & T G P E D B & 3,8,7,11 & 7,13,9,19,9,22 & P E T G D B & 8,5,6,9 \\
4,5,8,11 & E P T B G D & 4,11,3,8 & 23,12,19,14,14,20,11 & B P E T G D & 9,10,7,2 \\
4,24,2,2 & B T G P D E & 1,9,11,2 & 13,8,11,9 & T E P G B D & 2,7,11,1 \\
20,16,13,19,19,4 & P B T G D E & 11,9,1,2 & 19,13,14,8,13,11 & D E B T G P & 3,11,8,4 \\
5,8,7,2 & E T B D G P & 7,9,1,10 & 19,17,13,20,9,19,20 & D P T G E B & 10,1,7,9 \\
6,2,18,7 & T G E P D B & 1,9,2,11 & 13,9,24,19,4,5,13 & T G E D P B & 8,3,11,7 \\
19,20,20,2,7,14 & B T G D E P & 3,8,10,4 & 24,13,13,17,9,17,19 & P T B D G E & 3,11,8,4 \\
19,18,2,17,14 & B G D E P T & 7,11,1,2 & 2,4,8,19,9,17,7 & G E B P D T & 4,3,11,8 \\
20,9,4,7,19,2 & B P G T D E & 3,7,8,11 & 2,4,20,23,14 & T E D B P G & 9,2,1,11 \\
7,23,23,19,19,12,12 & G D E P B T & 4,11,8,3 & 9,7,2,19,13 & D P G B E T & 4,3,10,8 \\
13,23,13,4,11,8,4 & P B E T G D & 11,7,4,3 & 14,18,13,11,19,6,19 & B G T E P D & 2,9,10,1 \\
13,23,18,18,9,2 & E B P D T G & 9,2,7,11 & 16,21,2,9,7 & T D B G E P & 8,10,4,3 \\
9,24,4,20,20,16 & P E B D G T & 3,8,4,11 & 23,17,5,19,4,3 & P D T E B G & 2,10,9,7 \\
18,13,6,8,17,20,14 & E G D P B T & 9,11,2,1 & 13,4,17,11,23,12,14 & P G B D E T & 9,1,11,2 \\
9,8,9,2 & P D E G B T & 1,7,11,9 & 4,24,17,19,2,7,23 & G D E B T P & 10,4,7,8 \\
11,13,24,2,24,12,11 & G E B D P T & 7,8,3,11 & 1,24,20,13,19,17 & E D G P B T & 7,11,2,1 \\
20,23,23,10,9,23,7 & D T E P B G & 2,7,4,11 & 14,13,13,12,12,4,24 & B P D E T G & 4,11,8,3 \\
11,7,8,4,18,16 & P D G T B E & 11,7,4,8 & 19,2,7,9,13,7,8 & B E D G T P & 5,8,7,9 \\
19,9,9,13,9,6,2 & E B T G P D & 8,6,7,9 & 13,23,13,24,11,13 & P G T B D E & 9,2,10,1 \\
19,14,14,13,9,11,9 & D G E P T B & 10,4,7,8 & 4,22,7,8,6,22 & E D P T G B & 7,1,9,2 \\
9,11,14,13,24,11,14 & E P G T B D & 7,11,4,8 & 5,23,17,9,17 & T E D G B P & 1,9,2,11 \\
19,17,20,13,9,20,20 & P G B T D E & 1,9,7,10 & 20,2,20,5,13,20 & E T P B G D & 11,3,8,4 \\
23,12,2,18,20,18,23 & P T G E B D & 7,9,2,11 & 23,4,9,4,23,24,18 & P T G D E B & 11,4,7,8 \\
13,17,8,14,12,14,19 & G T P E B D & 9,10,1,7 & 18,19,14,15,18,17 & E G D T B P & 1,7,11,2 \\
7,11,14,8,6,20 & P E B D T G & 3,7,8,11 & 9,7,23,9,17 & B T P G D E & 4,11,3,8 \\
6,11,8,19,20,10,13 & B G T P E D & 3,11,7,8 & 4,8,11,2,2 & E D T B G P & 11,8,7,4 \\
4,6,11,20,6,20,9 & T B G E D P & 8,7,6,9 & 12,22,12,17,8,17,23 & D B E G T P & 4,8,11,3 \\
23,11,17,4,2 & P E G T B D & 7,9,11,1 & 13,11,6,7,12,11,9 & G D E P T B & 9,7,5,8 \\
17,4,13,17,19,8,2 & T B P G D E & 10,4,8,7 & 8,1,4,2 & G P T E D B & 1,9,11,2 \\
20,9,7,14,9 & P T B E D G & 10,4,8,3 & 14,22,11,4,16 & B E G P T D & 9,11,2,1 \\
18,8,9,19,13,11,20 & P T D E B G & 4,7,8,10 & 4,13,2,17,4,11 & T B E G D P & 8,4,10,7 \\
\bottomrule
\end{longtable}\par
\endgroup

\newpage
\subsection*{Offline Demonstrations (58)}
The 528-case offline subset is derived from the four return-request moments in each of the 58 demonstrations below. At each moment, we retain the recorded visual history and substitute another query. We keep queries with a unique correct object, exclude the originally recorded query, and exclude targets already returned in that history. First/last queries require at least two objects with the specified final count and a unique temporal answer. The resulting cases are 238, 166, 96, and 28 at the first through fourth request moments, respectively.

{\small Each case is a history--request-moment--query combination, not a new demonstration. The query columns list the four original recorded queries; the 528 substituted queries are listed in the accompanying data. The data also retain the original episode identifiers and correct object--drawer answers.\par}

\begingroup
\fontsize{9}{10}\selectfont
\setlength{\tabcolsep}{2pt}
\renewcommand{\arraystretch}{1.0}
\setlength{\LTleft}{0pt}\setlength{\LTright}{0pt}
\begin{longtable}{@{\extracolsep{\fill}}lll@{\hspace{12pt}}lll@{}}
\toprule
Interactions & Drawers 1--6 & Queries & Interactions & Drawers 1--6 & Queries \\
\midrule
\endfirsthead
\toprule
Interactions & Drawers 1--6 & Queries & Interactions & Drawers 1--6 & Queries \\
\midrule
\endhead
11,7,9,4,11,6 & D P G E B T & 5,8,9,7 & 13,12,11,9,2,19 & P E B T D G & 2,11,1,7 \\
9,24,6,4,12 & T B E G P D & 11,1,9,7 & 20,2,20,23,14,12,23 & G T D P E B & 7,2,11,9 \\
21,17,19,12,20,23 & G E P B D T & 7,2,11,1 & 17,6,8,9,4,6,14 & P B T E D G & 9,8,7,6 \\
13,23,8,15,19 & E D T P B G & 9,1,2,7 & 11,9,24,2,17,15 & D B P E G T & 3,8,7,4 \\
2,2,4,11 & E P B G D T & 11,7,1,9 & 14,9,11,20,9,19,17 & E G P B D T & 10,3,8,7 \\
9,8,20,22,13 & T B E D G P & 1,2,9,11 & 17,6,7,17,16 & D E T B P G & 9,1,2,11 \\
13,17,14,4,13,4,1 & P E B G D T & 8,6,9,5 & 11,11,2,2,9 & D B G E T P & 8,7,3,10 \\
4,24,20,20,23,24 & T D E P B G & 11,1,2,9 & 3,11,4,16,23,15 & B T G E P D & 11,3,8,4 \\
14,20,14,2,6 & D B T E P G & 9,2,11,1 & 17,10,13,23,20,24 & G P D T B E & 11,1,2,7 \\
6,5,7,13,8 & B G E D T P & 11,1,2,9 & 19,2,20,4,11,20 & G B P E T D & 7,11,3,4 \\
9,13,7,13,9 & T D P G B E & 3,8,4,10 & 23,5,17,2,23 & D G T P E B & 11,9,1,2 \\
8,19,19,17,5,11 & E D P T B G & 3,2,7,11 & 2,11,9,11,7 & D P B T E G & 8,7,11,3 \\
14,12,9,18,5,13,13 & T D B P E G & 11,7,3,4 & 19,23,7,9,19,13,6 & E T D B P G & 7,3,11,8 \\
6,6,4,17,13,13 & D G B T P E & 5,9,6,8 & 23,7,9,9,2,17,17 & D T G P B E & 8,3,7,5 \\
13,7,4,23 & T G D E P B & 7,11,2,1 & 12,17,12,13,14,18,16 & D B T G P E & 2,7,1,10 \\
19,19,13,22,17,23,24 & T E P D G B & 1,9,2,11 & 23,6,24,23,8,18 & D G E T P B & 7,11,9,1 \\
23,2,23,24,13,24,19 & D T B P E G & 8,11,4,3 & 12,12,7,8,21,8,17 & E G D B T P & 3,8,11,7 \\
19,14,14,17,18,15 & D P T E G B & 2,11,1,7 & 23,23,24,23,8,20 & T P G E B D & 2,9,11,1 \\
23,18,9,23,13,17 & G P B T E D & 11,1,9,2 & 24,14,8,7,24,10 & B G P E T D & 4,10,3,8 \\
13,19,20,23,10,13,17 & P B G T D E & 9,2,1,11 & 12,4,11,8,20 & B D P T E G & 1,7,9,11 \\
4,14,24,12,17,18,11 & T P D E G B & 11,2,4,7 & 9,11,14,14,14,13 & G T B D P E & 7,2,11,9 \\
2,7,24,8,4,19 & E T G D P B & 8,3,11,7 & 19,9,8,23,8 & B T D P E G & 7,11,9,1 \\
4,2,13,13,8 & D P E G T B & 4,8,10,3 & 9,7,18,6,6,14,11 & P E G B T D & 7,9,8,6 \\
23,19,10,23,19,19,24 & B E P G T D & 11,9,1,2 & 19,15,24,9,14 & G B D E T P & 1,2,7,11 \\
2,14,17,23,7,14,19 & B T P D G E & 8,4,3,7 & 17,13,17,9,11,5,2 & B D G P T E & 6,5,7,8 \\
18,17,2,13,23,2,14 & D G E B P T & 7,11,2,1 & 2,11,2,8,14,8,13 & P T G B E D & 9,7,8,6 \\
18,14,19,23,4,6,19 & T B G D P E & 8,4,3,7 & 19,2,4,2,9,18,9 & E D P B G T & 6,8,7,9 \\
16,8,2,23 & D G P T E B & 1,11,7,2 & 24,24,2,5,12,8,14 & E D B G T P & 4,10,8,7 \\
4,8,9,11,13 & P D E T G B & 2,11,1,9 & 6,6,11,20,14 & G B D T P E & 11,3,8,4 \\
\bottomrule
\end{longtable}\par
\endgroup

\newpage
\subsection*{Real-Robot Configurations (15; Two Queries Each)}\label{app:drawer_realrobot_configurations}
Real-robot evaluation uses the 15 drawer-object-query combinations listed below.

\begingroup
\fontsize{9}{10}\selectfont
\setlength{\tabcolsep}{2pt}
\renewcommand{\arraystretch}{1.0}
\setlength{\LTleft}{0pt}\setlength{\LTright}{0pt}
\begin{longtable}{@{\extracolsep{\fill}}lll@{\hspace{12pt}}lll@{}}
\toprule
Interactions & Drawers 1--6 & Queries & Interactions & Drawers 1--6 & Queries \\
\midrule
\endfirsthead
\toprule
Interactions & Drawers 1--6 & Queries & Interactions & Drawers 1--6 & Queries \\
\midrule
\endhead
13,23,8,15,19 & E D T P B G & 2,11 & 2,14,17,23,7,14,19 & B T P D G E & 7,8 \\
2,2,4,11 & E P B G D T & 7,9 & 12,17,12,13,14,18,16 & D B T G P E & 7,10 \\
9,8,20,22,13 & T B E D G P & 1,9 & 12,12,7,8,21,8,17 & E G D B T P & 3,10 \\
13,17,14,4,13,4,1 & P E B G D T & 5,8 & 9,11,14,14,14,13 & G T B D P E & 1,11 \\
8,19,19,17,5,11 & E D P T B G & 4,10 & 19,9,8,23,8 & B T D P E G & 1,11 \\
6,6,4,17,13,13 & D G B T P E & 5,8 & 9,7,18,6,6,14,11 & P E G B T D & 6,8 \\
19,14,14,17,18,15 & D P T E G B & 1,11 & 24,24,2,5,12,8,14 & E D B G T P & 7,10 \\
23,18,9,23,13,17 & G P B T E D & 2,9 &  &  &  \\
\bottomrule
\end{longtable}\par
\endgroup

\par\endgroup

\clearpage
\section{Implementation Details}
\label{app:implementation}

We initialize LongContextVLA from Qwen3.5-4B and fine-tune all layers.
For both the cup and drawer tasks, the policy receives a history of
top-down images sampled at 2\,Hz from the start of the episode,
together with the two current wrist images and the task instruction. Each top-down
frame is resized to $288\times512$ and contributes 72 visual tokens,
while each wrist image contributes 120 tokens. We retain up to 120
top-down frames for the cup task and 272 for the drawer task, sufficient
to cover the complete recorded demonstrations. The full model uses
128 and 224 reserved positions for parallel memory reasoning,
respectively.

Both policies use the ordered action tokenizer
(OAT)~\citep{liu2026oatpolicy} to encode continuous action chunks into
discrete tokens. They share a ten-dimensional action representation:
three dimensions for end-effector delta position, six for delta rotation
in the 6D rotation representation, and one for the absolute gripper position. The tokenizer specifications differ by task. The cup policy
encodes 30-step chunks (1 second at 30\,Hz) into 32 tokens, generated
in groups of $(1,1,2,4,8,16)$ through six sequential prediction calls.
The drawer policy encodes 45-step chunks (1.5 seconds) into 16 tokens,
generated in groups of $(1,1,2,4,8)$ through five sequential calls.
Their codebooks contain 4,096 and 1,920 entries, obtained through
finite scalar quantization with levels $(8,8,8,8)$ and $(8,8,6,5)$,
respectively. The tokenizers are fitted separately and kept frozen
during policy training.

All three model variants are trained for 4,000 optimizer updates
on the cup task and 20,000 updates on the drawer task. 
Task-specific settings are summarized in
Table~\ref{tab:policy_training}.

\begin{table}[H]
\centering
\small
\caption{Task-specific model and training settings for LongContextVLA.
Reserved reasoning positions are used by the full model.}
\label{tab:policy_training}
\begin{tabular}{@{}p{0.29\linewidth}p{0.33\linewidth}p{0.32\linewidth}@{}}
\toprule
Setting & Cup task & Drawer task \\
\midrule
Hardware per policy
& $2\times$ H200 GPUs
& $4\times$ H100 GPUs \\

Policy updates
& 4,000
& 20,000 \\

Batch size
& 64
& 64 \\

Learning rate
& $5\times10^{-6}$
& $10^{-5}$ \\

Warmup updates
& 500
& 20 \\

Gradient clipping
& Norm $1.0$
& Norm $1.0$ \\

Maximum top-down history
& 120 frames
& 272 frames \\

Parallel reasoning positions
& 128
& 224 \\

Action chunk
& 30 steps at 30\,Hz (1\,s)
& 45 steps at 30\,Hz (1.5\,s) \\

OAT tokens per chunk
& 32
& 16 \\

Codebook size
& 4,096
& 1,920 \\

Quantization levels
& $(8,8,8,8)$
& $(8,8,6,5)$ \\

Action-token groups
& $(1,1,2,4,8,16)$
& $(1,1,2,4,8)$ \\
\bottomrule
\end{tabular}
\end{table}

\paragraph{Training updates across methods.}
Table~\ref{tab:training_updates_all} summarizes the number of optimizer
updates for each method on the cup and drawer tasks. All models use
a global batch size of 64. For MemER, the two values denote updates
for the Qwen-based high-level policy and the $\pi_{0.5}$ low-level policy,
respectively. MemER's subtask prediction performance converged within
relatively few updates, likely benefiting from the Qwen backbone's
pretrained video-understanding capabilities. We observed similarly
fast convergence in subtask prediction for LongContextVLA, which
also uses a Qwen backbone. However, substantially more updates were
needed for its low-level action generation capabilities to converge.

\begin{table}[H]
\centering
\small
\caption{Training updates for all evaluated methods.}
\label{tab:training_updates_all}
\begin{tabular}{@{}lrr@{}}
\toprule
Method & Cup task & Drawer task \\
\midrule
$\pi_{0.7}$                           & 30,000 & 7,000 \\
MemER (Qwen / $\pi_{0.5}$)            & 1,000 / 20,000 & 4,000 / 10,000 \\
SimpleMemVLA                         & 11,000 & 23,000 \\
LongContextVLA (subtask)              & 4,000 & 20,000 \\
LongContextVLA (reasoning + subtask)  & 4,000 & 20,000 \\
LongContextVLA (full, ours)           & 4,000 & 20,000 \\
\bottomrule
\end{tabular}
\end{table}

\end{document}